%% file: main.tex
\documentclass{article}

\usepackage{arxiv}

\usepackage[utf8]{inputenc}
\usepackage[T1]{fontenc}
\usepackage{microtype}
\usepackage{graphicx}
\usepackage{subcaption}
\usepackage{booktabs}
\usepackage{array}
\usepackage{float}
\usepackage[numbers,square,sort&compress]{natbib}   %
\usepackage{xcolor}
\usepackage{url}
\usepackage{amsmath}
\usepackage{amssymb}
\usepackage{mathtools}
\usepackage{amsthm}
\usepackage{fontawesome5}
\definecolor{linkblue}{HTML}{1F4E9E}
\usepackage[colorlinks,allcolors=linkblue]{hyperref}
\usepackage[capitalize,noabbrev]{cleveref}
\usepackage[textsize=tiny]{todonotes}
\input{macros}    %
\input{numbers}   %
\arxivversiontrue

\newcommand{\namecite}[2]{(#1~\citep{#2})}

\newcommand{\halfwidthfig}[2]{%
  \begin{minipage}[c]{3.25in}#1\end{minipage}\hfill
  \begin{minipage}[c]{\dimexpr\textwidth-3.25in-1.2em\relax}#2\end{minipage}}

\newcommand{\papertitle}{Plans, Not Positions: Discrete Step Codes as Compact, Editable Text Latents}
\title{\papertitle}
\hypersetup{pdftitle={\papertitle}}

\AtBeginDocument{\newgeometry{textheight=9.05in,textwidth=6.5in,top=1in,headheight=14pt,headsep=16pt,footskip=28pt}}
\renewcommand{\headeright}{}
\renewcommand{\undertitle}{}
\renewcommand{\shorttitle}{Plans, Not Positions: Discrete Step Codes as Compact, Editable Text Latents}
\makeatletter
\renewcommand{\paragraph}{\@startsection{paragraph}{4}{\z@}{0.8ex \@plus 0.3ex \@minus 0.2ex}{-0.8em}{\normalsize\bfseries}}
\renewcommand{\footnotesize}{\@setfontsize\footnotesize\@viiipt{9.5}}   %
\renewenvironment{table}{\@float{table}}{\end@float}                     %
\renewenvironment{abstract}{\begin{center}\bfseries Abstract\end{center}\vspace{-6pt}\begin{list}{}{\leftmargin=0.35in\rightmargin=0.35in\topsep=0pt}\item\relax\small}{\end{list}}

\newcommand{\authorblock}[3]{%
  \begin{minipage}[t]{0.24\textwidth}\centering
    {\normalsize\bfseries #1}\\[2pt]{\small #2}\ifx\relax#3\relax\else\\[1pt]{\footnotesize\ttfamily #3}\fi
  \end{minipage}}
\newcommand{\affA}{\textsuperscript{\normalfont\textdagger}}
\newcommand{\affB}{\textsuperscript{\normalfont\textdaggerdbl}}
\newcommand{\affC}{\textsuperscript{\normalfont\textsection}}
\newcommand{\affD}{\textsuperscript{\normalfont\textparagraph}}
\newcommand{\resourcelink}[3]{\href{#1}{\mbox{#2\hspace{0.35em}\textsf{\small #3}}}}
\newcommand{\hflogo}{\raisebox{-0.22em}{\includegraphics[height=1.15em]{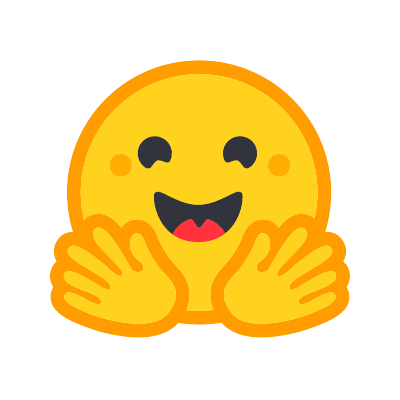}}}
\renewcommand{\maketitle}{%
  \thispagestyle{plain}%
  \vspace*{-26pt}
  \begin{center}
    \hrule height 2pt\vspace{11pt}
    {\LARGE\scshape \raisebox{-0.12em}{\includegraphics[height=1.05em]{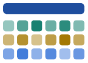}}\hspace{0.45em}Plans, Not Positions:\\[2pt] Discrete Step Codes as Compact, Editable Text Latents\par}\vspace{10pt}
    \hrule height 2pt\vspace{12pt}
    \authorblocks\par\vspace{11pt}
    \resourcelink{\codeurl}{\textcolor{black}{\faGithub}}{Code}\hspace{2em}%
    \resourcelink{\modelurl}{\hflogo}{Models}\hspace{2em}%
    \resourcelink{\pageurl}{\faGlobe}{Project page}
  \end{center}\vspace{-2pt}}
\makeatother

\newcommand{\codeurl}{https://github.com/mhtjsh/plans-not-positions}
\newcommand{\modelurl}{https://huggingface.co/tbhmohit}
\newcommand{\pageurl}{https://mhtjsh.github.io/plans-not-positions/}
\newcommand{\authorblocks}{%
  \authorblock{Mohit Joshi\affA\affB\textsuperscript{\normalfont *}}{\affA Indian AI Research Organisation, India\\\affB Bubbllabs}{mpjoshi2425@gmail.com\\mohit.joshi@iairo.ai}\hfill
  \authorblock{Soumyadeep Nag\affC}{\affC Indian Statistical Institute\\Kolkata, India}{}\hfill
  \authorblock{Vasu Sharma\affD}{\affD Carnegie Mellon University, USA}{}\hfill
  \authorblock{Amit Sheth\affA}{\affA Indian AI Research Organisation, India}{}\par\vspace{5pt}
  {\footnotesize\textsuperscript{*}Corresponding author}}
\hypersetup{pdfauthor={Mohit Joshi, Soumyadeep Nag, Vasu Sharma, Amit Sheth}}
\date{}

\begin{document}
\maketitle

\begin{abstract}
Concept models first write a compact latent that fixes what an answer will say, then decode it into text. They are judged by that text, which hides whether a failure lies in the latent or in the generator that predicts it. We measure the two apart. Decoding the encoded reference answer, we ask how many entropy-coded bits a latent needs to reach a given task score, and whether changing one symbol changes only the text it describes. We also propose Discrete Step Codes (\ours): one discrete gist code per answer and a small trace code per step, learned by reconstruction through a decoder that writes all steps in parallel. What a code is attached to matters. On grade-school derivations, the same model at the same size recovers \igsmDtwobEnd{} of the answers when its codes follow the steps and \igsmDtwoEnd{} when they follow fixed runs of positions, and NCM, which codes runs of positions, needs \igsmPlNcmRatio{} times the bits of \ours{} to reach its score (\tsiPlNcmRatio{} times on stories, \xsumPlNcmRatio{} times on news summaries). On derivations and stories, editing one trace code rewrites its step and, by design, no other. Generating from the prompt is the open problem. \ours{} is close to a masked diffusion model of its size on derivations and behind autoregressive models on all three tasks, because its planners spend several times the bits a token model needs for the whole answer: the codes are easy to decode and hard to predict.
\end{abstract}

\begin{figure}[!hb]
  \centering
  \includegraphics[width=\textwidth]{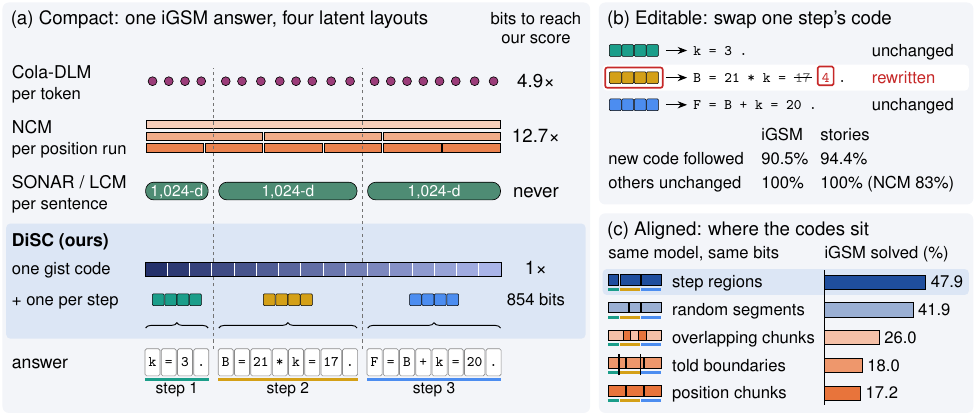}
  \caption{\textbf{What one latent symbol can describe.} \textbf{(a)} One iGSM answer under four latent layouts (schematic). Cola-DLM keeps a latent per token; NCM lays codes over runs of positions at several scales, which cross the dashed step boundaries; SONAR keeps one vector per sentence; \ours{} keeps one gist code (blue bar) and one trace code per step (a row of four squares). Right: the bits each latent needs to reach our score, as a multiple of our \igsmPlOursBits{}. SONAR's decoder paraphrases and never reaches it. On stories the multiples are \tsiPlNcmRatio{} for NCM and \tsiPlColaRatio{} for Cola-DLM, on summaries \xsumPlNcmRatio{} and \xsumPlColaRatio{}. iGSM computes modulo 23, so $21\cdot3=17$. \textbf{(b)} Replacing one trace code rewrites its step and leaves the others as they were (\cref{sec:decisions}); NCM is read on stories at a matched size. \textbf{(c)} The same model at the same size, here without a gist code, with trace codes laid over steps, over fixed chunks of positions, or in three layouts in between (\cref{sec:steps}); with its gist code \ours{} recovers \igsmOursKfour{}.}
  \label{fig:teaser}
\end{figure}

\section{Introduction}
\label{sec:intro}

Autoregressive language models write an answer one token at a time. Concept models write it in two moves: a generator predicts a compact latent that settles what the answer will say, and a decoder turns the latent into tokens, many of them at once \citep{kaiser2018latent,zhang2023planner,lcm2024,zhu2025sld,guo2026cola,kumbong2026ncm}. The hope is content decided in a few symbols and text written in a few sequential calls, without the weakness of masked diffusion models, which commit many tokens per call but sample them independently of one another \citep{sahoo2024mdlm,nie2025llada,feng2025theoretical}.

Whether the hope holds is hard to tell from how these models are evaluated. They are compared by the text the whole system writes, and that text answers two questions at once: how much of an answer the latent can hold, and how well the generator predicts the latent. A low score may come from a latent too poor to describe the answer or from a good latent that is hard to predict, and the remedies differ. The latents also disagree on what one symbol should describe. NCM (next-concept modelling) covers the answer with codes over runs of positions at twelve scales, Cola-DLM keeps one latent per token, Large Concept Models predict one SONAR vector per sentence \citep{duquenne2023sonar,lcm2024}, and PLANNER compresses a whole paragraph into one latent \citep{zhang2023planner}. To our knowledge, these choices have not been compared on one scale.

We take the generator out and measure the latent itself. Each latent is computed from the reference answer, decoded back into text, scored with the task's own metric, and sized by its entropy-coded length (\cref{sec:measure}). Two questions can then be answered before any generator exists. How many bits does a latent need to reach a given score? And does changing one of its symbols change only the part of the text that symbol describes? The size of a latent is worth knowing although text itself is cheap to store, because a generator has to predict every bit of it before the first token is written. We ask both questions of three published latents, of variational autoencoders (VAEs) we train for rate on our own data, and of a new latent built around an answer's steps.

That latent, Discrete Step Codes (\ours), describes an answer by one \emph{gist code} for the whole answer and one small \emph{trace code} per step (\cref{fig:teaser}). Together they are the \emph{plan} of the answer, and its units are steps, not positions. A step is one step of a derivation or one sentence of a story, found by punctuation alone. In \cref{fig:teaser}, the steps $k=3$, $B=21\cdot k=17$ and $F=B+k=20$ (the letters are the problem's own variables) each have their own trace code, and replacing the second code rewrites the second step and nothing else. All codes are short strings of discrete symbols. They are learned by reconstructing the answer through a decoder that writes every step in the same few calls, and two planners then learn to predict them from the prompt.

We test this on grade-school derivations \namecite{iGSM}{ye2025physics21}, stories written to an instruction \namecite{TinyStories-Instruct}{eldan2023tinystories} and one-sentence news summaries \namecite{XSum}{narayan2018xsum}. Our contributions are a way to measure a latent apart from its generator, a discrete latent attached to steps, and four findings.
\begin{itemize}\setlength\itemsep{2pt}
  \item \textbf{Step codes are compact among concept latents} (\cref{sec:bits}). NCM needs \igsmPlNcmRatio, \tsiPlNcmRatio{} and \xsumPlNcmRatio{} times our bits to reach our score on derivations, stories and summaries; Cola-DLM's VAE needs \igsmPlColaRatio{} and \tsiPlColaRatio{} times on the first two and about as many on the third. On stories the lead over NCM rests on our decoder reading the prompt, and VAEs trained for rate are smaller than our codes on two tasks.
  \item \textbf{On derivations, the unit matters} (\cref{sec:steps}). Without a gist code, the same model recovers \igsmDtwobEnd{} of derivations with codes on steps and \igsmDtwoEnd{} with codes on fixed runs of positions. Regions with the steps' lengths in shuffled order recover most of that difference when the codes are large and none of it when they are small. On stories the two layouts tie.
  \item \textbf{A trace code decides its step} (\cref{sec:decisions}). Re-encoding one derivation step with a changed value makes the decoder write the new value in \igsmEditFollow{} of edits; a story sentence given another sentence's code follows it in \tsiSwapFollow{} of pairs, a summary in only \xsumSwapFollow. Other steps cannot change, by design.
  \item \textbf{Predicting the codes is the bottleneck} (\cref{sec:prompt}). From the prompt, \ours{} is close to a masked diffusion model of its size on derivations, behind the better of that model's two samplers on stories, and behind it on summaries; autoregressive models lead on all three. Given the encoded codes, the same decoder recovers \igsmOursKfour{} of derivations.
\end{itemize}
A concept model's latent therefore deserves its own numbers next to the score of the text: the bits it needs at a task's score and the unit its symbols describe. For our own line of work, the findings point to planners that work through a derivation and to step codes trained with a rate term (\cref{sec:limits}).

\section{Measuring a latent}
\label{sec:measure}

A concept model has an encoder that turns an answer $\y$ into a latent $c$, a decoder that turns $c$ back into text, and a generator that predicts $c$ from the prompt $\x$. We measure the latent with the generator removed: encode the reference answer, decode it, and score the text. Whatever is lost at this point cannot be blamed on prediction. \Cref{tab:latents} lists the latents we compare. Our decoder reads the prompt, and so does Cola-DLM's in its own system; those of NCM and SONAR do not, so we also train a version of our model that never sees the prompt (\cref{sec:bits}).

\begin{table}[t]
  \centering\small
  \caption{\textbf{The latents we compare, and what one symbol of each describes.} NCM \citep{kumbong2026ncm}; Cola-DLM's text VAE \citep{guo2026cola}; SONAR \citep{duquenne2023sonar}, the sentence space of Large Concept Models \citep{lcm2024}; two VAEs we train for rate with Cola-DLM's recipe; and ours. All are read on the same answers with the same judges and the same entropy coder. ``Rate term'': the training loss penalises the size of the latent. ``Reads prompt'': the decoder sees the prompt as well as the latent. Sizes and recipes: \cref{sec:setup,app:plans}.}
  \label{tab:latents}
  \setlength{\tabcolsep}{4pt}
  \begin{tabular}{@{}>{\raggedright\arraybackslash}p{0.15\textwidth}>{\raggedright\arraybackslash}p{0.25\textwidth}>{\raggedright\arraybackslash}p{0.17\textwidth}>{\raggedright\arraybackslash}p{0.11\textwidth}>{\raggedright\arraybackslash}p{0.07\textwidth}>{\raggedright\arraybackslash}p{0.16\textwidth}@{}}
    \toprule
    latent & one symbol describes & values & rate term & reads prompt & measured here \\
    \midrule
    NCM & a run of positions, 12 scales & residual VQ, 12 bits & none & no & trained here \\
    Cola-DLM VAE & one token & 16-dim.\ Gaussian & KL & yes & as released \\
    SONAR & one sentence & 1{,}024-dim.\ vector & none & no & as released \\
    VAE, per token & one token & 16-dim.\ Gaussian & KL & no & trained here \\
    VAE, per step & one step & 256-dim.\ Gaussian & KL & no & trained here \\
    \ours{} (ours) & answer (gist), step (trace) & FSQ, 9.97 bits & none & yes & \cref{sec:method} \\
    \bottomrule
  \end{tabular}
\end{table}

\paragraph{Bits at a task score.} The decoded text is scored with the task's standard metric (\cref{sec:setup}). The latent is sized by the bits an entropy coder needs to store it, with one table of symbol frequencies per slot, fitted on 2{,}048 training answers; the coder ignores the dependence between slots, which treats every latent alike. A slot is one position of our codes, one level of NCM's, or one dimension of a continuous latent. Continuous latents are first rounded to a grid, and changing the spacing of the grid traces a curve of score against bits. We compare latents by the bits each needs to reach \emph{our score}, the score of our model with its gist code and four trace-code slots per step, interpolating between the two measured points on either side of it. The tables are fitted after training, so it does not matter whether a latent was trained to be small.

\paragraph{Which unit?} Published latents differ in their encoders, decoders and training as well as in their unit, so comparing them cannot isolate the unit. We vary the unit inside one model: the same architecture, data and size, with trace codes laid over the steps of the answer (\emph{step regions}) or over fixed runs of positions (\emph{position chunks}), and three layouts in between (\cref{sec:steps}).

\paragraph{Edits and generation.} To see whether a code speaks only for its own unit, we re-encode one edited unit, or give it the code of a unit from another answer, and decode. As in studies of model editing \citep{meng2022rome,hase2023localization}, we ask whether the edited unit follows its new code and whether the rest of the text stays as it was (\cref{sec:decisions}). Last, the planners predict the codes from the prompt, and we read the score of the text against \emph{sequential calls}, the passes that must run one after another for one answer (\cref{sec:prompt}).

\paragraph{Three quantities in bits.} The \emph{size} of a latent is the cost of storing the codes of a given answer, and it compares latents. The \emph{rate} of our planners is the cost of predicting those codes from the prompt, and a token model's \emph{code length} is the cost of predicting the answer itself from the prompt; these two compare ways of generating (\cref{sec:prompt}). On iGSM they are \igsmPlOursBits, \igsmBitsPlanners{} and, for GPT, \igsmInfoBitsGpt{} bits per answer.

\section{Discrete Step Codes}
\label{sec:method}

\begin{figure}[t]
  \centering
  \includegraphics[width=\textwidth]{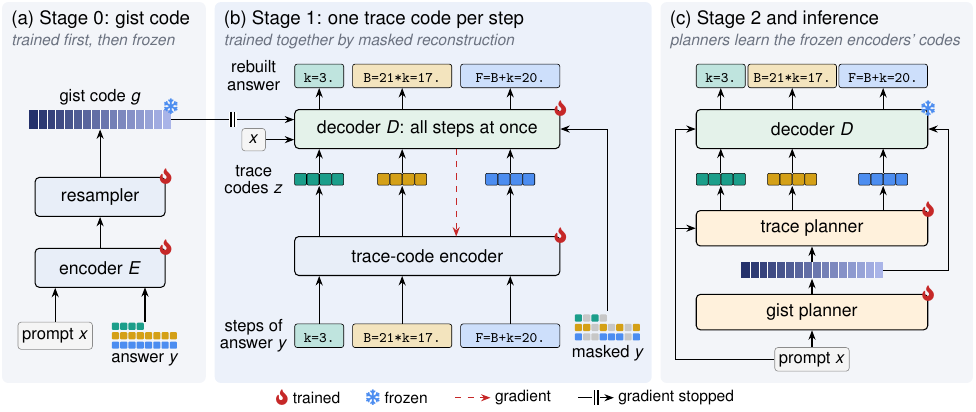}
  \caption{\textbf{\ours{} is trained in three stages, each on the frozen output of the one before.} \textbf{(a)} Stage 0 learns the gist code $\Splan$ from the prompt and the answer; the encoder is then frozen. \textbf{(b)} Stage 1 learns one trace code $\C_b$ per step together with the decoder $D$ by masked reconstruction. The decoder writes every step at once; each step reads the gist code, the prompt and its own trace code, and the gradient stops at the frozen gist code. \textbf{(c)} Stage 2 trains two planners to predict these codes from the prompt; at inference they replace the encoders, and an iGSM answer takes \igsmCallsOurs{} sequential calls. All modules, sizes, masks and losses are drawn in \cref{fig:arch-full}.}
  \label{fig:arch}
\end{figure}

\ours{} lays an answer $\y$ to a prompt $\x$ out on a grid with one row of $L$ positions per step: 16 rows of 40 positions on iGSM, 34 rows of 16 on TinyStories-Instruct and 4 rows of 16 on XSum. Steps are found by a generic rule, with no segmenter trained for the task: a step ends at sentence-final punctuation or at a line break. On iGSM a step is one step of the derivation, on TinyStories-Instruct one sentence. A step longer than $L$ continues on the next row, and the decoder also predicts the padding that ends each row, so it decides how long the answer is. An XSum summary is a single sentence longer than a row, so there each ``step'' is a run of 16 tokens and step alignment plays no part in our XSum results. The codes of an answer are its gist code $\Splan$ and one trace code $\C_b$ per row $b$. Both are strings of discrete symbols from finite scalar quantisation \namecite{FSQ}{mentzer2024fsq}, which rounds four numbers to $(8,5,5,5)$ levels; a symbol thus takes one of 1{,}000 values (9.97 bits), and gradients pass through the rounding unchanged.

\paragraph{Stage 0: the gist code.} A 4-layer encoder $E$ reads the prompt and the answer, and a Perceiver resampler \citep{jaegle2021perceiver} with 16 learned queries compresses its states into the gist code: 16 slots of two symbols, 319 bits. The code is \emph{nested}. Readers are trained on random prefixes of its slots, so the first slots carry what matters most \citep{kusupati2022matryoshka,bachmann2025flextok}. Learned end to end with a decoder, the gist code collapsed to a few distinct values, so we train it in phases. $E$ first learns masked language modelling. The gist code then learns to restate what a frozen copy of $E$ sees in each step and in the whole answer (a regression loss $\mathcal{L}_{\mathrm{reg}}$), while telling its answer apart from the others in the batch (a contrastive loss $\mathcal{L}_{\mathrm{nce}}$) \citep{oord2018cpc}. Only at the end does masked reconstruction through an auxiliary decoder, $\mathcal{L}^0_{\mathrm{rec}}+\tfrac12(\mathcal{L}_{\mathrm{reg}}+\mathcal{L}_{\mathrm{nce}})$, shape it. With this schedule all 16 slots stay in use (\cref{app:history}).

\paragraph{Stage 1: the trace codes.} For every row, a second resampler with eight queries reads the row's tokens through the frozen encoder and a small adapter. It also reads the prompt and the whole answer through attention layers whose output starts at zero, so context enters a trace code only where reconstruction pays for it. FSQ turns the result into eight nested slots of two symbols. The number of slots the decoder reads is the \emph{code depth} $\kslots$.

\paragraph{The decoder.} The decoder $D$ is an 8-layer transformer whose self-attention stays inside a row. Each row sees its own tokens, its own trace code, the gist code and the prompt, but nothing of the other rows, which lets $D$ write all steps in the same calls. The trace-code encoder and the decoder train together by masked reconstruction,
\begin{equation}
\label{eq:stage1}
\mathcal{L} = \mathbb{E}_{m,\kslots,M}\Big[-\tfrac{1}{|M|}\textstyle\sum_{i\in M}\log p_{D}\big(y_i \mid \tilde{\y},\, \operatorname{sg}[\Splan_{\le m}],\, \C_{b(i),\le\kslots},\, \x\big)\Big] + \mathcal{L}_{\mathrm{guard}},
\end{equation}
where $\tilde{\y}$ is the answer with the positions $M$ masked, $b(i)$ is the row of position $i$, and $\operatorname{sg}$ stops the gradient. The prefix length $m$ and the depth $\kslots\in\{0,1,2,4,8\}$ are drawn per example, so one trained model can be read at every size. $\mathcal{L}_{\mathrm{guard}}$ is a small penalty that keeps the inputs of FSQ from collapsing (\cref{app:training}); there is no codebook, commitment or rate term. Because the decoder already has the prompt and the gist code, a trace code helps only by supplying what those leave open about its step.

\begin{figure}[t]
  \centering
  \includegraphics[width=\textwidth]{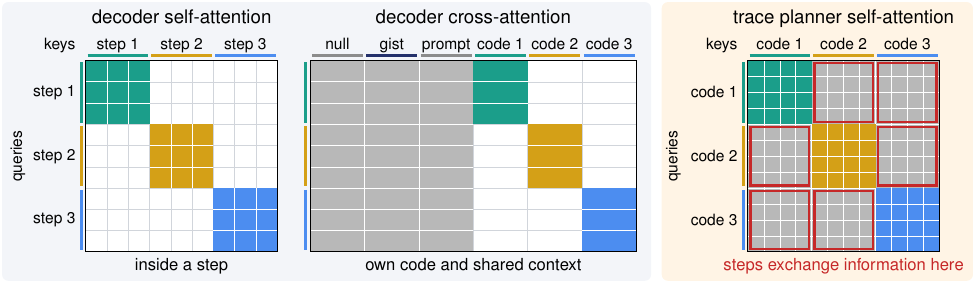}
  \caption{\textbf{Written from the prompt, steps exchange information only in the trace planner.} Rows are queries, columns are keys, and colour marks the step. In the decoder, self-attention stays inside a step, and cross-attention reads the step's own trace code next to what all steps share: the gist code, the prompt and an empty slot. Only the trace planner attends across steps (red outlines).}
  \label{fig:steps-talk}
\end{figure}

\paragraph{Stage 2: the planners.} The frozen encoders turn every training answer into its codes, and two planners learn to write those codes from the prompt. The gist planner (17.2M parameters) writes the gist code in six groups of slots, one group per call. The trace planner (12.5M) writes the first four slots of every trace code by masked diffusion \citep{sahoo2024mdlm}, committing in each call every symbol it predicts with probability at least 0.9. When an answer is written from the prompt, the trace planner's self-attention is the only place where steps exchange information (\cref{fig:steps-talk}). The planners' rate is the number of bits they spend on the codes, $R=-\log_2 \pi_{\Splan}(\Splan\mid\x)-\log_2 \pi_{\C}(\C\mid\Splan,\x)$ per answer; for the trace planner we use the upper bound given by its training objective.

\paragraph{Decoding.} The decoder starts from an all-masked grid. In each call and in every row it commits the masked positions whose top probability is at least 0.1, at least one and at most a quarter of the row. Encoded codes take 5 to 8 such calls; from the prompt, the planners' calls come on top.

\begin{figure}[t]
  \centering
  \includegraphics[width=\textwidth]{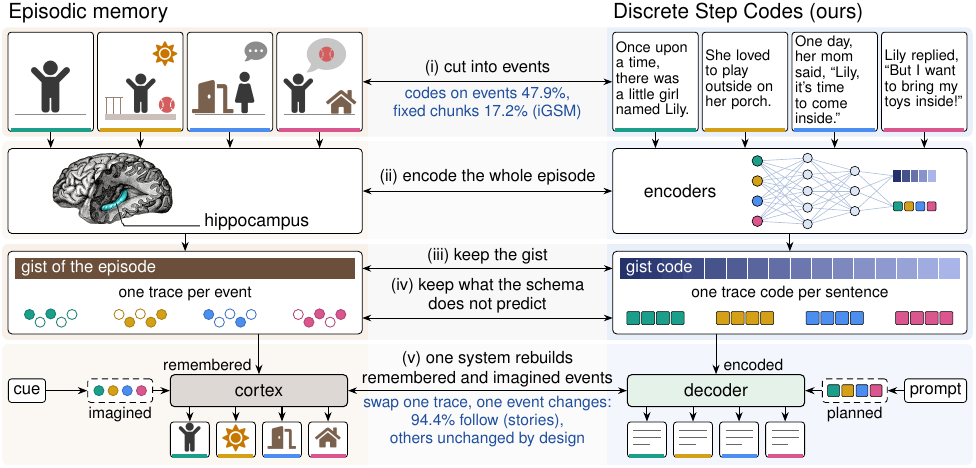}
  \caption{\textbf{The layout of \ours{} follows accounts of episodic memory.} Left: an experience is cut into events, encoded as a whole, and kept as a gist of the episode plus a trace for each event; one system rebuilds remembered and imagined events. Right: \ours{} cuts an answer into sentences and keeps one gist code and one trace code per sentence; one decoder writes from encoded and from planned codes. The analogy motivated the design and is not evidence for it. Blue text marks where a prediction it suggests is measured. Story from TinyStories-Instruct; brain from Gray's Anatomy (1918), Fig.~739, public domain, cropped.}
  \label{fig:analogy}
\end{figure}

\paragraph{Where the layout comes from.} The split into one gist and separate traces comes from accounts of episodic memory (\cref{fig:analogy}). People cut an experience into events \citep{zacks2007event,baldassano2017discovering}, keep a gist that outlasts the details \citep{reyna1995fuzzy}, and store in the trace of each event above all what their schema does not predict \citep{vankesteren2012schema}; the system that recalls events also imagines new ones \citep{schacter2007cognitive,hassabis2007patients}. We took the layout from these accounts and tested it like any other design choice. The analogy suggests that codes attached to events should keep more of the answer than codes over fixed chunks, which holds on derivations but not on stories (\cref{sec:steps}), and that replacing one trace should change one event (\cref{sec:decisions}). It breaks down in places: recall runs event by event, whereas our decoder writes all steps at once (\cref{app:analogy}).

\section{Experimental setup}
\label{sec:setup}

\paragraph{Tasks.} The three tasks differ in how much of the answer the prompt fixes (\cref{app:tasks}). \textbf{iGSM} \citep{ye2025physics21} asks for the worked solution of a synthetic grade-school problem with arithmetic modulo 23, and the prompt determines every value (2.9M training problems). \textbf{TinyStories-Instruct} \citep{eldan2023tinystories} asks for a short story that follows an instruction naming features, words to use and a sentence to include (2.26M stories). \textbf{XSum} \citep{narayan2018xsum} asks for a one-sentence summary of a BBC article (202.5k pairs). Each task has one score from 0 to 100: solution accuracy on iGSM (the final value is right and every step is a correct definition), constraint accuracy on TinyStories-Instruct (the story uses every required word, on the 239 development prompts that require any), and ROUGE-L on XSum \citep{lin2004rouge}.

\paragraph{Systems.} Every system we train sees the same rows and trains until its development loss stops improving. \ours{} has 45.2M trainable parameters in stage 1 on iGSM and 48.3M on the other tasks, a frozen gist encoder, and planners of 17.2M and 12.5M. NCM \citep{kumbong2026ncm} keeps its released code, model sizes and numbers of updates, at our batch size of 64 instead of its 4{,}096 for the tokenizer and 2{,}048 for the generator, so it sees fewer sequences than in its paper (\cref{app:baselines}); its tokenizer has twelve code levels (nine on the shorter XSum answers), and an 88.9M generator writes one level per call.

\paragraph{Other baselines.} A masked diffusion model of our size (48 to 53M) is decoded with LLaDA's confidence rule and with MDLM's sampler \citep{sahoo2024mdlm,nie2025llada}. The flat model is our decoder with full self-attention and no codes. The autoregressive models are a GPT of the masked diffusion model's shape and an autoregressive version of our decoder. The main systems have two seeds. Cola-DLM's text VAE (502M parameters) and SONAR's encoder and decoder are read as released, on text they were not trained for.

\paragraph{VAEs trained for rate.} Our loss never asks the codes to be small. To see what a rate term would buy, we also train Cola-DLM's VAE recipe on our data at our size, with a KL penalty of weight $\beta\in\{0.1,1\}$: once with one 16-dimensional latent per token, as in Cola-DLM, and once with one 256-dimensional latent per step (\cref{app:plans}). These models have no generator and measure the latent alone.

\paragraph{Controls.} Each control changes one thing in our own model and has one seed. The \emph{prompt-blind} model replaces the prompt with a constant token everywhere, which puts it on NCM's footing. Step regions and position chunks drop the gist code and lay the trace codes over steps or over runs of 22 positions (on iGSM); nothing else differs between them. Three further layouts, run on iGSM only, take step regions apart. \emph{Random segments} keep each answer's own step lengths in shuffled order. \emph{Told boundaries} are position chunks whose decoder is told which step each position belongs to. \emph{Overlapping chunks} are position chunks whose decoder also reads the codes of both neighbouring chunks. The iGSM result for position chunks was known when we specified the other controls; for each of those we wrote down what its outcomes would mean before reading it. Controls are read at their final checkpoint.

\paragraph{Readings.} Every reading uses the same 384 development rows per task. Rates carry 95\% Wilson intervals, ROUGE scores bootstrap intervals, and paired comparisons use exact McNemar tests. The sealed test sets have not been opened. \Cref{sec:bits,sec:steps,sec:decisions} decode \emph{encoded codes}, which come from the reference answer and measure the latent; \cref{sec:prompt} decodes \emph{planned codes}, which come from the prompt and measure the system.

\section{How many bits?}
\label{sec:bits}

\begin{figure}[t]
  \centering
  \includegraphics[width=\textwidth]{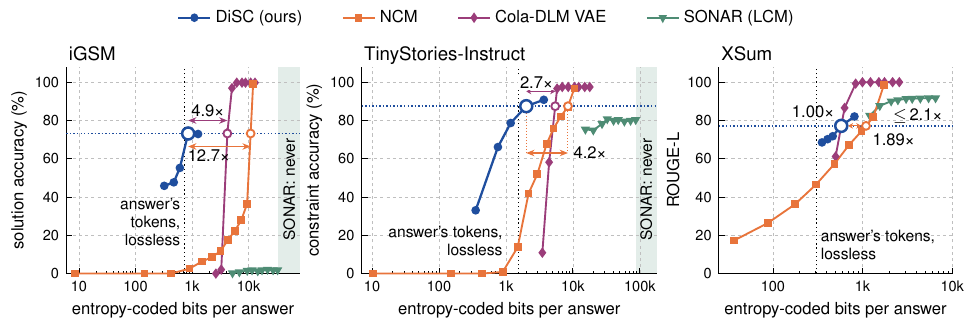}
  \caption{\textbf{To reach our score, NCM needs more bits than our step codes on every task, and Cola-DLM's VAE on two of three.} Score of the text decoded from each latent against the latent's entropy-coded size. Ours: the gist code alone, then with trace codes of depth 1, 2, 4 and 8. NCM: its first levels. Cola-DLM and SONAR: as released, at several rounding steps. Horizontal dotted line: our score at depth 4 (open circle); arrows give each latent's bits as a multiple of ours at that score. SONAR never reaches it on iGSM and stories; on XSum its smallest measured size already scores above it. Vertical dotted line: the answer's own tokens stored without loss. Logarithmic horizontal axis.}
  \label{fig:bits}
\end{figure}

\begin{table}[t]
  \centering\small
  \caption{\textbf{Bits each latent needs to reach our score}, with the multiple of our bits in brackets, on the same 384 development answers. Our score is that of the gist code with four trace slots per step (seed 0). ``Never'': not reached at any measured size (best score in brackets). ``$\le$'': the smallest measured size already scores above ours. ``Not run'': on TinyStories-Instruct the per-step VAE was trained at one KL weight. The last row of the top block stores the answer's tokens with a frequency code and loses nothing.}
  \label{tab:plans}
  \input{tables/tab_plans}
\end{table}

If the planners always predicted the right codes, how well would the decoder do, and what would the codes cost? With the gist code and four trace slots per step, \ours{} recovers \igsmPlOursScore\% of iGSM derivations at \igsmPlOursBits{} bits per answer, meets the constraints of \tsiPlOursScore\% of stories at \tsiPlOursBits{} bits, and reaches ROUGE-L \xsumPlOursScore{} on XSum at \xsumPlOursBits{} bits. \Cref{fig:bits} and \cref{tab:plans} show how many bits the other latents need to match these scores. Depth 4 is our reference because it is the depth the trace planner writes.

\paragraph{Published latents.} NCM needs \igsmPlNcmRatio, \tsiPlNcmRatio{} and \xsumPlNcmRatio{} times our bits. Its tokenizer can store the answers almost perfectly: with all its levels it recovers \igsmNcmFull{} of derivations and \tsiNcmFull{} of stories and reaches ROUGE-L \xsumNcmFull{} on summaries. The gap opens when its levels are cut to our size. Cola-DLM's VAE needs \igsmPlColaRatio{} and \tsiPlColaRatio{} times our bits on iGSM and stories, and the same number on XSum (\xsumPlColaRatio). SONAR never reaches our score on iGSM or stories, because its decoder paraphrases, and a paraphrased step or a replaced required word counts as an error. On XSum we can only say that SONAR needs at most \xsumPlSonarRatio{} times our bits. Cola-DLM and SONAR were trained on general text, so these numbers describe the released models on new kinds of text. The reference point matters too: against our codes at depth 8, NCM stays larger on every task, whereas Cola-DLM's VAE becomes the smaller one on XSum (\cref{tab:depth-ratios}).

\paragraph{Who reads the prompt.} Our decoder does, and so does Cola-DLM's in its own system, so we give Cola-DLM's decoder the exact latents of the prompt and count only those of the answer. Without them it needs \igsmPlColaAloneRatio, \tsiPlColaAloneRatio{} and \xsumPlColaAloneRatio{} times our bits. The decoders of NCM and SONAR never see the prompt. Trained without it, our model keeps its lead over NCM on two tasks. On iGSM the blind model recovers \igsmBlindPlScore\% of derivations at \igsmBlindPlBits{} bits, and NCM needs \igsmBlindPlNcmRatio{} times as many to match it; on XSum NCM needs \xsumBlindPlNcmRatio{} times. On TinyStories-Instruct the order reverses. The blind model meets the constraints of only \tsiBlindPlScore\% of stories at \tsiBlindPlBits{} bits, and NCM matches that with \tsiBlindPlNcmRatio{} times its bits, as do the VAEs we train for rate. The samples show why: a decoder that sees the instruction can copy the required words, while without it the codes keep the plot of a story and swap the specific words (\cref{app:blind-samples}). On stories, our advantage over NCM comes from reading the prompt.

\begin{figure}[t]
  \centering
  \includegraphics[width=\textwidth]{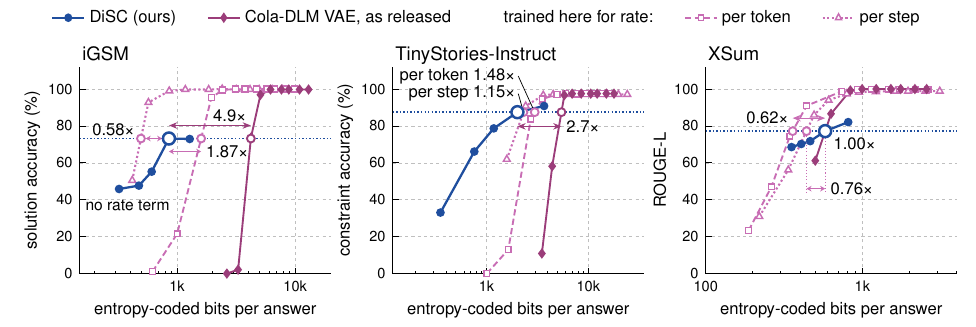}
  \caption{\textbf{Trained for rate on our data, a VAE can need fewer bits than our codes, and on derivations the smallest is attached to steps.} Same axes as \cref{fig:bits}. Our codes, which have no rate term, against Cola-DLM's VAE as released and the same recipe trained here with a KL weight of 0.1, with one latent per token or one per step; the VAEs trained here do not read the prompt. Labels give each latent's bits as a multiple of ours at our score.}
  \label{fig:rate}
\end{figure}

\paragraph{Latents trained for rate.} Nothing in our loss rewards a short code. The VAEs we train with a KL penalty show what such a reward can buy (\cref{fig:rate}). With one latent per step, Cola-DLM's recipe needs \igsmPlStepVaeBetaSmallRatio{} times our bits on iGSM, and with one latent per token \xsumPlVaeBetaSmallRatio{} times on XSum. On stories both need more than our codes at depth 4 (\tsiPlVaeBetaSmallRatio{} and \tsiPlStepVaeBetaSmallRatio{} times), and that again rests on our decoder reading the prompt. Data, objective and model size all differ from the released VAE, so we cannot tell which of them makes the difference. The result still shows what our codes lack. A rate term is the obvious next ingredient, and on derivations the smallest latent it produces is again attached to steps.

\paragraph{What the bits include.} The text itself is cheap to store. A plain frequency code holds an answer's tokens without loss in \igsmPlTextBits, \tsiPlTextBits{} and \xsumPlTextBits{} bits on the three tasks, fewer than every published latent and fewer than ours; only the per-step VAE trained for rate on iGSM goes below it (\igsmPlStepVaeBetaSmallBits{} bits). A latent is therefore not a way to store text. It is the set of decisions a generator must predict before any token is written, and its size is the price of those decisions. Two checks keep the comparison between latents fair. Our bits include where each step ends and how many steps there are, because our decoder writes both, while Cola-DLM and SONAR are given these counts; charging them would move no ratio by more than 1\%. And the prompt alone does not explain our side: with no codes, our decoder recovers \igsmZero{} of derivations, meets the constraints of \tsiZero{} of stories and reaches ROUGE-L \xsumZero{} on summaries (\cref{app:bits}).

\section{Steps or positions?}
\label{sec:steps}

\begin{figure}[t]
  \centering
  \includegraphics[width=\textwidth]{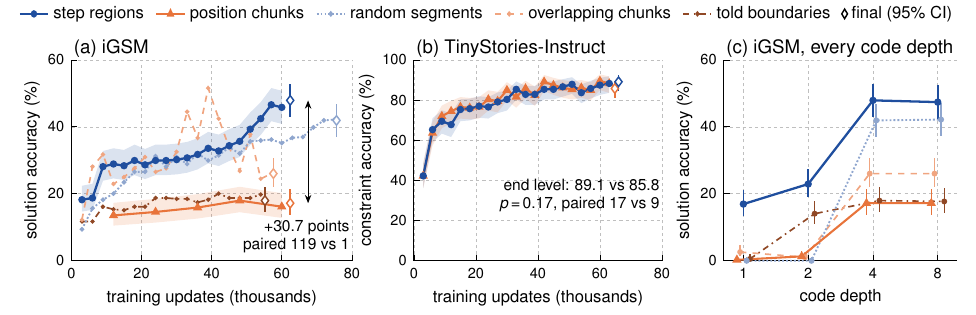}
  \caption{\textbf{On derivations, codes over steps beat codes over position chunks; on stories the two tie.} Trace codes without a gist code, decoded from the reference answer. \textbf{(a)} iGSM and \textbf{(b)} TinyStories-Instruct: score over training for step regions (blue circles) and position chunks (orange triangles), with 95\% Wilson bands; thin lines in (a) are the three layouts in between. Diamonds mark final checkpoints. \textbf{(c)} iGSM at every code depth, at the final checkpoints.}
  \label{fig:controls}
\end{figure}

\begin{table}[t]
  \centering\small
  \caption{\textbf{Only step regions work at every code depth and write well-formed steps.} iGSM, final checkpoints, no gist code, 384 development problems; the layouts are defined in \cref{sec:setup}. ``Steps split'': share of reference steps whose tokens fall into more than one region (a step longer than a row continues on the next, so step regions split a few). ``Paired'': problems recovered only by this layout and only by step regions, at depth 4. ``Malformed'': share of written steps the judge cannot parse, at depth 4.}
  \label{tab:controls}
  \input{tables/tab_controls}
\end{table}

The latents of \cref{sec:bits} differ in everything at once. Here only the layout of the trace codes changes. Step regions and position chunks are the same model without a gist code, with the same encoder, decoder, prompt access and number of symbols, and their entropy-coded sizes are close: \igsmStepsBits{} bits for step regions and \igsmChunksBits{} for position chunks on iGSM, \tsiStepsBits{} and \tsiChunksBits{} on TinyStories-Instruct.

\paragraph{Derivations.} On iGSM, step regions recover \igsmDtwobEnd{} of derivations (95\% interval \igsmDtwobEndLo{} to \igsmDtwobEndHi) and position chunks \igsmDtwoEnd{} (\cref{fig:controls}a). Of the \igsmEndPairN{} problems, \igsmEndDtwobOnly{} are recovered only with step regions and \igsmEndDtwoOnly{} only with position chunks (exact McNemar $p=\igsmEndPairP$), and step regions lead at every update we read.

\paragraph{Stories and summaries.} On TinyStories-Instruct the two layouts tie at \tsiDtwobEnd{} and \tsiDtwoEnd{} of stories ($p=\tsiEndPairP$), and their curves stay together throughout training (\cref{fig:controls}b). XSum cannot tell them apart: the sentence of a summary is longer than a row, and both layouts cut it into the same 16-token pieces on \xsumGridSame{} of \xsumDevN{} development summaries.

\paragraph{What makes a step region work?} A step region keeps the tokens of a step together, marks where the step ends, and matches the steps in number and length. Telling position chunks where the steps end barely helps (\igsmCtlTold). Letting each chunk also read its neighbours' codes ends at \igsmCtlOverlap, but that run is unstable: it led step regions by \igsmCtlOverlapPeak{} to \igsmCtlOverlapPeakRef{} at \igsmCtlOverlapPeakU{} updates and then fell, while its development loss stayed flat (\cref{fig:controls}a). With one seed, we cannot say whether reading neighbouring codes would close the gap. Random segments, with the steps' own lengths in shuffled order, come closest. At depth 4 they recover \igsmCtlShuffled{} of derivations, six points behind step regions ($p=\igsmCtlShuffledP$): matching the lengths of the steps closes most of the gap, and their position closes the rest.

\paragraph{Small codes need whole steps.} The difference alignment makes shows best when the codes are small (\cref{fig:controls}c, \cref{tab:controls}). With one or two slots per region, step regions recover \igsmCtlStepsKone{} and \igsmCtlStepsKtwo{} of derivations, random segments none, and no other layout more than \igsmCtlToldKtwo. Step regions are also the only layout that writes well-formed steps: the judge cannot parse at most \igsmCtlStepsMalformedMax{} of their steps at any depth, against \igsmCtlShuffledMalformed{} to \igsmCtlChunksMalformed{} for the other layouts at depth 4. The decoder attends only within a region, so when a boundary cuts a step in two, the halves never see each other, and half a step is easy to get wrong. In a derivation each step states a value that later steps use, and a small code can describe one whole step but not the middle of two.

\section{Editing one step}
\label{sec:decisions}

\begin{figure}[t]
  \centering
  \includegraphics[width=\textwidth]{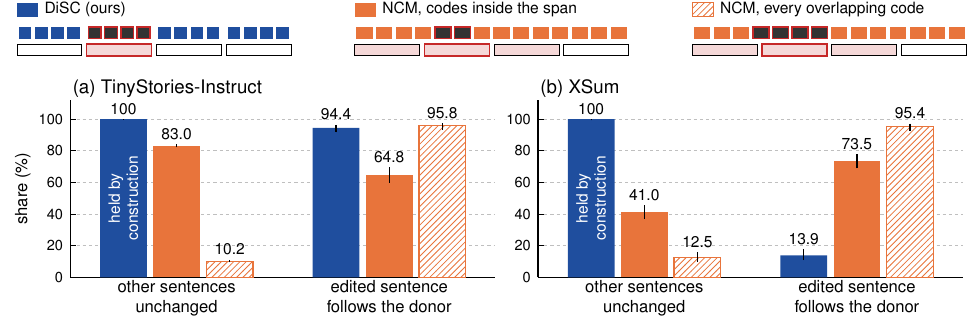}
  \caption{\textbf{On stories, our codes rewrite one sentence and leave the rest alone; NCM's codes at our size do one or the other.} Top (illustrative): the swapped codes (dark) over the regions of an answer; the edited region is outlined in red and regions that can change are tinted. Bars: the codes of one region replaced with another example's (378 story pairs, 373 summary pairs). Shown are the share of the other sentences decoded unchanged and the share of edited regions closer to the other example's text than to their own (for NCM, its text at the replaced positions), for our trace codes and for NCM's codes at the level nearest our size, replacing either the codes inside the region or every code that overlaps it; 95\% Wilson intervals. Our other regions cannot read the edited code, so they stay unchanged by construction. On XSum most of the content sits in our gist code, and the edited region follows less often.}
  \label{fig:e1}
\end{figure}

The trace codes are trained to help the decoder rebuild the answer. Does each one also speak for its own step alone, so that changing the code changes that step and nothing else? We test this with interchange interventions \citep{geiger2021causal}: change one trace code, keep everything else fixed, decode, and compare.

\paragraph{The step follows its code.} On iGSM we change the value of one step in the reference answer, re-encode that step alone, and decode. The decoder writes the new value in \igsmEditFollow{} of \igsmEditN{} edits, although the prompt and the gist code still describe the original problem (\cref{fig:teaser}b). The value a step writes is held in its own code; the decoder does not recompute it from the prompt. On TinyStories-Instruct we give a sentence the trace code of a sentence from another story, and it comes out closer to that sentence than to its own in \tsiSwapFollow{} of 378 pairs. On XSum only \xsumSwapFollow{} and \xsumSwapFollowSone{} of pairs follow (seeds 0 and 1). A summary lives mostly in its gist code: swapping the gist code instead changes almost all of it (\xsumSSwapKept{} of regions stay the same).

\paragraph{Locality is built in.} In our decoder a step reads only its own tokens and its own trace code, so no other step can change when one code does. What the test can show is whether the edited step follows its code, and how codes laid over positions behave. We run the same swap on NCM at the level nearest our size, replacing either the codes inside one sentence's span or every code that overlaps it (\cref{fig:e1}), and score NCM's span against the other example's text at the replaced positions. On stories, replacing only the codes inside the span keeps \tsiEoneNcmIntactIn{} of the other sentences unchanged, and the span follows in \tsiEoneNcmSpanIn{} of pairs; in \tsiEoneNcmEmptyIn{} of the 378 pairs no code lies wholly inside the span, so nothing changes. Replacing every overlapping code makes the span follow in \tsiEoneNcmSpanOver{} of pairs, as often as ours, but keeps only \tsiEoneNcmIntactOver{} of the other sentences unchanged. Codes over positions thus either miss part of the sentence or rewrite its neighbours.

Scored against the other example's sentence, as ours are, NCM's spans follow less often (\tsiEoneNcmFollowIn{} and \tsiEoneNcmFollowOver). At its full size, \tsiEoneNcmFullRatio{} times ours, NCM's inside edits are local too: \tsiEoneNcmFullIntactIn{} of the other sentences stay unchanged and the span follows in \tsiEoneNcmFullSpanIn{} of pairs. On XSum, NCM's edited span follows its new codes more often than ours (\xsumEoneNcmSpanIn{} and \xsumEoneNcmSpanOver), because our summaries keep their content in the gist code.

\paragraph{What locality costs.} A step written from its own code alone cannot see which names the other steps chose. On iGSM this is the main way decoding from encoded codes fails: most wrong answers use a variable that no step defines (\cref{sec:window}). When every step may read every trace code, the same codes recover \igsmWindow{} of derivations instead of \igsmOursKfour{} (\igsmWindowSone{} instead of \igsmOursKfourSone{} for the second seed), at no extra bits, but an edit to one code can then reach other steps. On stories and summaries, whose steps share fewer names, the two decoders score the same.

\section{Generating from the prompt}
\label{sec:prompt}

\begin{figure}[t]
  \centering
  \includegraphics[width=\textwidth]{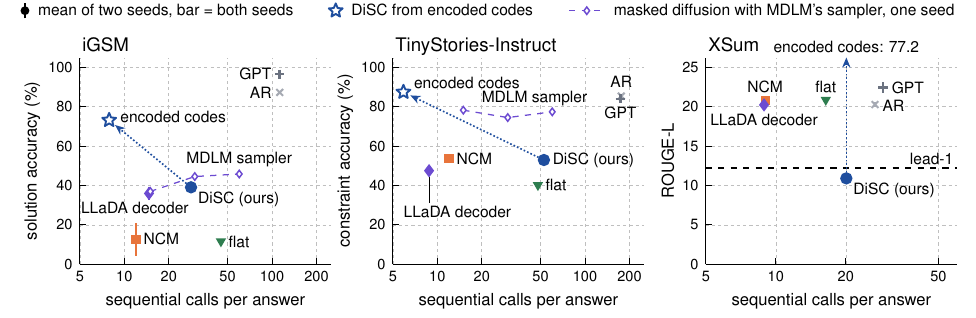}
  \caption{\textbf{From the prompt, \ours{} is close to a masked diffusion model of its size on derivations, behind it on stories and summaries, and behind autoregressive models on all three.} Score of the generated text against sequential calls per answer; points are means of two seeds, bars span the two. Masked diffusion: LLaDA's decoder (filled) and MDLM's sampler at 15, 30 and 60 calls (hollow, one seed, not run on XSum). Star and arrow: \ours{} decoded from the encoded codes of the reference answer, the score it would reach with perfect planners (off the axis on XSum). Dashed line: the first sentence of the article. Logarithmic horizontal axis. All numbers: \cref{tab:prompt,tab:mdlm}.}
  \label{fig:prompt}
\end{figure}

At inference the planners predict the codes from the prompt and the decoder writes the answer. \Cref{fig:prompt} places every system by its score and its sequential calls, and \cref{tab:prompt} adds its compute.

\paragraph{Derivations.} \ours{} solves \igsmPoOurs{} of iGSM problems with both seeds, in \igsmCallsOurs{} calls. A masked diffusion model of the same size solves \igsmPoLlada{} and \igsmPoLladaSone{} in \igsmCallsLlada{} calls with LLaDA's decoder, and \igsmMdlmFifteen{} in 15 calls or \igsmMdlmSixty{} in 60 with MDLM's sampler. Without codes, our decoder solves \igsmPoFlat{}, so the plan is worth more than three times what the decoder gets from the prompt alone. NCM solves \igsmPoNcm{} and \igsmPoNcmSone{} with its two seeds. The autoregressive models are far ahead (GPT \igsmPoGpt) in four times our calls. Calls are not compute, however: with a key-value cache GPT spends \igsmTfGpt{} TFLOPs per answer, \ours{} \igsmTfOurs{} and masked diffusion \igsmTfLlada.

\paragraph{Stories and summaries.} On TinyStories-Instruct \ours{} reaches \tsiPoOurs{} and \tsiPoOursSone{} in \tsiCallsOurs{} calls. That is level with NCM (\tsiPoNcm) and above the masked diffusion model with LLaDA's decoder (\tsiPoLlada), but far below the same model with MDLM's sampler (\tsiMdlmFifteen{} in 15 calls) and below the autoregressive models (up to \tsiPoAr). On XSum \ours{} reaches ROUGE-L \xsumPoOurs{} and \xsumPoOursSone, below the article's first sentence (\xsumPoLeadOne), while NCM, masked diffusion and GPT reach \xsumPoLlada{} to \xsumPoGpt.

\paragraph{The decoder is not the limit.} From encoded codes the decoder recovers \igsmOursKfour{} of derivations in about 8 calls. To find where generated answers go wrong, we take iGSM answers written from the prompt and replace the planned code of one wrong step with that step's encoded code, changing nothing else. The step becomes right in \igsmRepair{} of cases (\igsmRepairK{} of \igsmRepairN), and the swap never breaks a step that was already right (\igsmBreakK{} of \igsmBreakN). The errors are in the codes the planners write.

\paragraph{What the planners pay.} The codes are a function of the prompt and the answer, so the information they leave open once the prompt is known, $H(c\mid\x)$, is at most what the answer itself leaves open, and any token model's code length for the answer bounds that from above. The planners' expected rate is this unavoidable part plus their modelling error,
\begin{equation}
\label{eq:ratesplit}
\mathbb{E}[R] = H(c\mid\x) + \mathbb{E}_{\x}\,\mathrm{KL}\big(p(c\mid\x)\,\big\|\,\pi(c\mid\x)\big),
\end{equation}
in bits, with $\pi=\pi_{\Splan}\pi_{\C}$; the trace planner's bound adds its own gap. \Cref{tab:planner-bits} compares the planners' rate with the bits GPT needs for the whole answer. The difference is a lower bound on the error, and on all three tasks it is most of what the planners pay. On iGSM the prompt determines the whole answer, yet the gist planner recovers only half of the gist code's bits from it. Predicting the codes of a derivation means carrying out the derivation inside 128 symbols in a few rounds, while a token model works through it one token at a time. Codes that are easy to decode can be hard to predict.

\begin{table}[t]
  \centering\small
  \caption{\textbf{Most of what the planners pay is modelling error.} Bits per answer on the development set. The error is at least the planners' rate minus GPT's code length for the same answer, because the codes cannot leave more open than the answer does. Last row: the share of the gist code's bits that the gist planner recovers from the prompt, from its cross-entropy with and without it (\cref{app:budget}).}
  \label{tab:planner-bits}
  \begin{tabular}{@{}lrrr@{}}
    \toprule
    & iGSM & TinyStories-Instruct & XSum \\
    \midrule
    planners' rate for the codes & \igsmBitsPlanners & \tsiBitsPlanners & \xsumBitsPlanners \\
    GPT's code length for the answer & \igsmInfoBitsGpt & \tsiBitsGpt & \xsumBitsGpt \\
    modelling error, at least & \igsmModelErrMin & \tsiModelErrMin & \xsumModelErrMin \\
    \midrule
    gist code recovered from the prompt & \igsmGResolvedPct\% & \tsiGResolvedPct\% & \xsumGResolvedPct\% \\
    \bottomrule
  \end{tabular}
\end{table}

\paragraph{Changes do not spread.} When one step of a derivation changes, the steps that use its value should change too. We change one value in an iGSM answer and let each system rewrite only the steps that depend on it (\igsmXdepN{} steps in \igsmXdepTargets{} answers). GPT writes the correct new value in \igsmXdepGpt{} of these steps and the autoregressive version of our decoder in \igsmXdepAr. The parallel models mostly do not: masked diffusion manages \igsmXdepLlada, the flat model \igsmXdepFlat, and \ours{} \igsmXdepOurs{} (\igsmXdepNoise{} when nothing was edited), although its trace planner rewrites the codes of exactly these steps. The planner seems to rely on the prompt more than on the codes already on the grid.

\paragraph{What did not close the gap.} We tried two changes on iGSM. Giving the trace planner more passes per call, 8 or 16 instead of 4, moves the score from \igsmPassesPoFour{} to \igsmPassesPoEight{} and \igsmPassesPoSixteen{}, too little to tell apart on 384 problems. Fine-tuning the decoder on a mix of encoded and planned codes, so that it might forgive the planners' mistakes, lowers the score from \igsmTunedPoStart{} to \igsmTunedPoEnd{}; the decoder learns to rely on its codes less, and from encoded codes it falls to \igsmTunedTrueEnd{} (\cref{app:closing}). Neither change helps, and the planners themselves have to get the codes right.

\section{Related work}
\label{sec:related}

\paragraph{Concept models.} The Latent Transformer writes a short discrete code autoregressively and decodes all tokens from it at once \citep{kaiser2018latent}, building on vector-quantised autoencoders \citep{vandenoord2017vqvae}, and latent-GLAT guides parallel decoding with discrete latents \citep{bao2022latentglat}. Later models diffuse continuous latents of a paragraph \citep{zhang2023planner,lovelace2023ld4lg}, of each sentence \citep{lcm2024,zhu2025sld}, of each reasoning step \citep{ladir2026} or of each token \citep{guo2026cola}, or write residual codes over positions, one level per call \citep{kumbong2026ncm}. Our codes are discrete like NCM's and attached to steps like those of \citet{zhu2025sld} and \citet{ladir2026}.

To our knowledge, no earlier work learns discrete per-step codes by reconstruction through a parallel decoder and predicts them with a parallel planner, or compares latents attached to tokens, positions, sentences and steps by their bits at a task's own score.

\paragraph{Masked diffusion.} Diffusion language models denoise token embeddings \citep{li2022diffusionlm} or fill in masked tokens \citep{lou2024sedd,sahoo2024mdlm,nie2025llada}, as MaskGIT does for images \citep{chang2022maskgit}. Tokens committed in the same call are sampled independently, so getting a whole sequence right takes more calls as the sequence grows \citep{feng2025theoretical}, and analyses of parallel decoding relate the number of rounds to the information the text carries \citep{bits2rounds2025}. Committing only confident tokens saves calls \citep{wu2025fastdllm}, and details of the sampler can change the measured quality \citep{zheng2025masked}, as they do for the masked model we compare with. Our decoder is a masked model too, but the tokens it commits together belong to different steps whose content the plan has already fixed.

\paragraph{Plans and steps.} Classical text generators decide what to say sentence by sentence before choosing words \citep{reiter2000building,gatt2018survey}, and studies of speech suggest that people plan in clause-sized units \citep{ford1978planning,levelt1989speaking,bock1994grammatical}. Neural systems plan with content plans \citep{puduppully2019data}, with planning tokens \citep{wang2024planning}, or with discrete latent tokens inside a reasoning trace \citep{su2025tokenassorted}, all written and decoded autoregressively; skeleton-of-thought prompting writes the points of an outline in parallel \citep{ning2024sot}. EM-LLM cuts a model's context into events and retrieves whole events \citep{fountas2025human}, and generative accounts of memory rebuild an episode from a compressed trace \citep{spens2024generative}. We share their layout, not their models.

\paragraph{Measuring and editing latents.} Text autoencoders are usually compared by how well they reconstruct at a given code size \citep{kaiser2018latent,lcm2024,lossytextae2026}; we compare them at the score of the task the text has to solve. Codes that can be cut at any prefix are used for retrieval, images and multimodal models \citep{kusupati2022matryoshka,bachmann2025flextok,cai2025matryoshka}. Interchange interventions are a standard test of what a representation encodes \citep{geiger2021causal,li2023othello,heimersheim2024patching}, and work on model editing reports the success of an edit and its side effects separately \citep{meng2022rome,hase2023localization}, as we do for our codes and NCM's.

\section{Conclusion and discussion}
\label{sec:limits}
\label{sec:discussion}

A concept model makes two bets: that a compact latent can hold an answer, and that a generator can predict it. Measured apart, the two bets come out differently here. The first pays off when the latent is attached to the right unit. On derivations, codes that follow the steps hold far more of the answer than codes of the same size over positions, and each can be edited on its own. The second bet does not pay off yet. Codes that settle a derivation in 128 symbols leave the work of the derivation to whatever predicts them, and our planners, small masked models, do not do that work. A single score for the generated text would have hidden this. Two further numbers show it, the bits a latent needs at a task's score and the score of the text decoded from encoded codes, and we suggest that work on concept models report both.

\paragraph{Scope.} Our models have 45 to 90 million parameters and are trained on synthetic derivations, synthetic stories and news summaries; larger models and open-ended text may order the latents differently. Steps are found by punctuation, not learned. The benefit of following them is shown on derivations only, the controls have one seed each, and the score of our own codes on derivations varies between seeds (\igsmOursKfour{} and \igsmOursKfourSone). NCM was trained on fewer sequences than in its paper, and Cola-DLM and SONAR were read on text they were not trained for. From the prompt, the gist code clearly helps only on derivations; on summaries the system scores higher without it (\cref{tab:prompt}). We count sequential calls and FLOPs and do not measure latency; per iGSM answer \ours{} spends more FLOPs than a cached GPT, and we do not claim a better parallel generator.

\paragraph{Outlook.} Two extensions follow, and our first attempts at each show what they must avoid. The first is a rate term for step codes. A per-step VAE trained for rate needs \igsmPlStepVaeBetaSmallRatio{} times our bits on derivations, but charging our codes a rate under a jointly trained planner emptied the slots that hold the values (\cref{app:history}), so the penalty has to spare what the task score needs. The second is planners that compute. More passes per call did not help, and a planner that writes one step per call did worse than parallel rounds (\cref{app:history}); a planner that writes intermediate tokens before each code, or one that starts from a pretrained language model's reading of the prompt, may. Tasks whose prompt states most of the plan, such as describing a table of data \citep{puduppully2019data}, would be an easier place to try both.

\section*{Broader impact statement}
The models here are small (45 to 90M parameters) and trained on synthetic arithmetic, synthetic children's stories and news summaries. We see no direct risk beyond those of text generation in general. A latent whose codes can be edited one step at a time could make generated text easier to inspect and correct, although our planners do not yet carry such an edit to the steps that depend on it (\cref{sec:prompt}).

\section*{Reproducibility}

Code for training and evaluation: \url{\codeurl}. Every checkpoint behind a reported number, with its configuration and seed: \url{\modelurl}. Project page: \url{\pageurl}.

{\small\setlength{\bibsep}{2.5pt plus 0.5pt}
\bibliography{references}
\bibliographystyle{unsrtnat}}
\clearpage
\appendix\crefalias{section}{appendix}\crefalias{subsection}{appendix}
\small

\section*{\Large Appendix}

\noindent
\begin{tabular}{@{}p{0.03\textwidth}p{0.85\textwidth}r@{}}
\ref*{app:method-details} & \nameref*{app:method-details} & \pageref*{app:method-details} \\
\ref*{app:analogy} & \nameref*{app:analogy} & \pageref*{app:analogy} \\
\ref*{app:glossary} & \nameref*{app:glossary} & \pageref*{app:glossary} \\
\ref*{app:arch} & \nameref*{app:arch} & \pageref*{app:arch} \\
\ref*{app:training} & \nameref*{app:training} & \pageref*{app:training} \\
\ref*{app:tasks} & \nameref*{app:tasks} & \pageref*{app:tasks} \\
\ref*{app:baselines} & \nameref*{app:baselines} & \pageref*{app:baselines} \\
\ref*{app:bits} & \nameref*{app:bits} & \pageref*{app:bits} \\
\ref*{app:plans} & \nameref*{app:plans} & \pageref*{app:plans} \\
\ref*{app:results} & \nameref*{app:results} & \pageref*{app:results} \\
\ref*{app:prompt-table} & \nameref*{app:prompt-table} & \pageref*{app:prompt-table} \\
\ref*{app:edit} & \nameref*{app:edit} & \pageref*{app:edit} \\
\ref*{sec:window} & \nameref*{sec:window} & \pageref*{sec:window} \\
\ref*{app:blind-samples} & \nameref*{app:blind-samples} & \pageref*{app:blind-samples} \\
\ref*{app:depth} & \nameref*{app:depth} & \pageref*{app:depth} \\

\ref*{app:repro} & \nameref*{app:repro} & \pageref*{app:repro} \\

\ref*{app:history} & \nameref*{app:history} & \pageref*{app:history} \\
\end{tabular}
\vspace{1em}

\section{Method details}
\label{app:method-details}

This section gives every block, objective and decoding rule of the method in \cref{sec:method}.

\begin{figure*}[t]
  \centering
  \includegraphics[width=\textwidth]{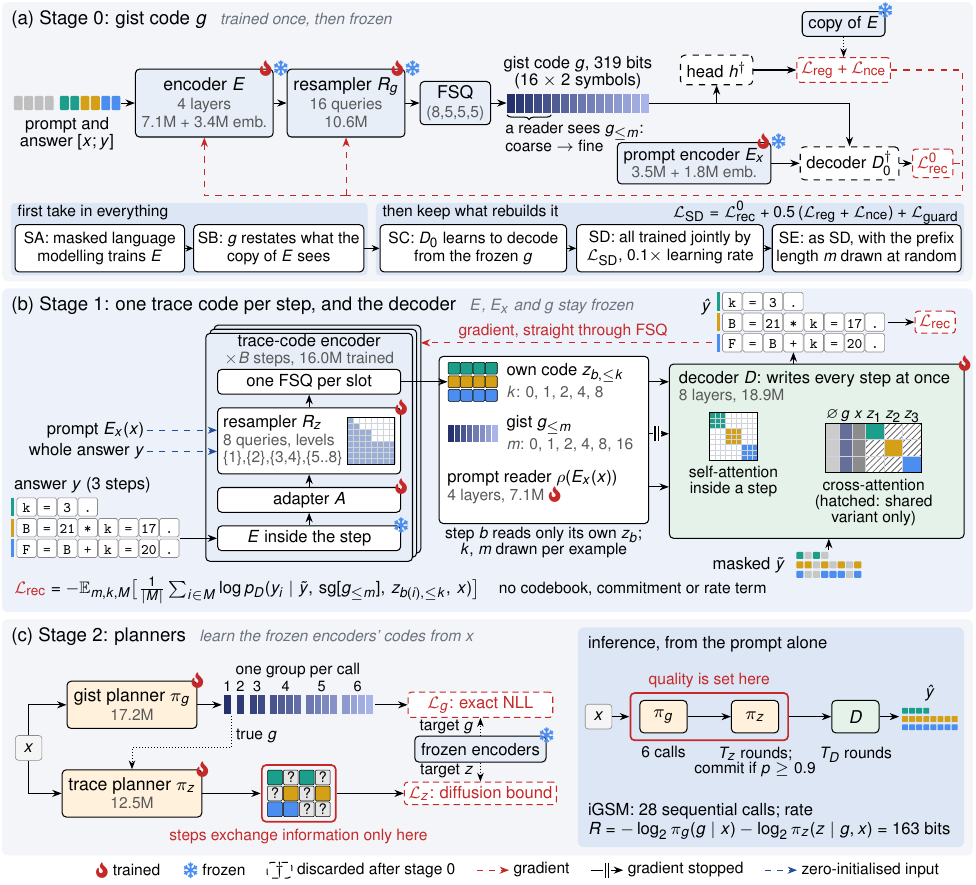}
  \caption{\textbf{The full training pipeline of \ours{}, with every module size, mask and loss weight (iGSM).} Bands (a) to (c) are the three stages of \cref{fig:arch}, each read left to right; the five stage-0 phases are written out under (a). \textbf{(a)} The auxiliary decoder $D_0$ also reads the prompt encoder $E_x$, and the head $h$ regresses the states of a frozen copy of $E$; $\mathcal{L}_{\mathrm{SD}}$ is the loss of the joint phase, trained at $0.1\times$ the learning rate. \textbf{(b)} The staircase in $R_{\C}$ is the block-causal self-attention over the nested slot levels $\{1\},\{2\},\{3,4\},\{5..8\}$; the 16.0M parameters cover the adapter, $R_{\C}$ and its FSQ, not the frozen $E$. The decoder's cross-attention (rows: steps) reads a null slot $\varnothing$, $\Splan$, $\x$ and the step's own code; hatched cells are open only in the shared variant. The code depth $\kslots$ and the gist prefix $m$ are drawn per example. \textbf{(c)} The gist planner writes one group of slots per call; the trace planner reads the true $\Splan$ in training and at inference commits every symbol with $p\ge0.9$. Masked positions, code chips and mask sizes are illustrative.}
  \label{fig:arch-full}
\end{figure*}

\begin{figure*}[t]
  \centering
  \includegraphics[width=\textwidth]{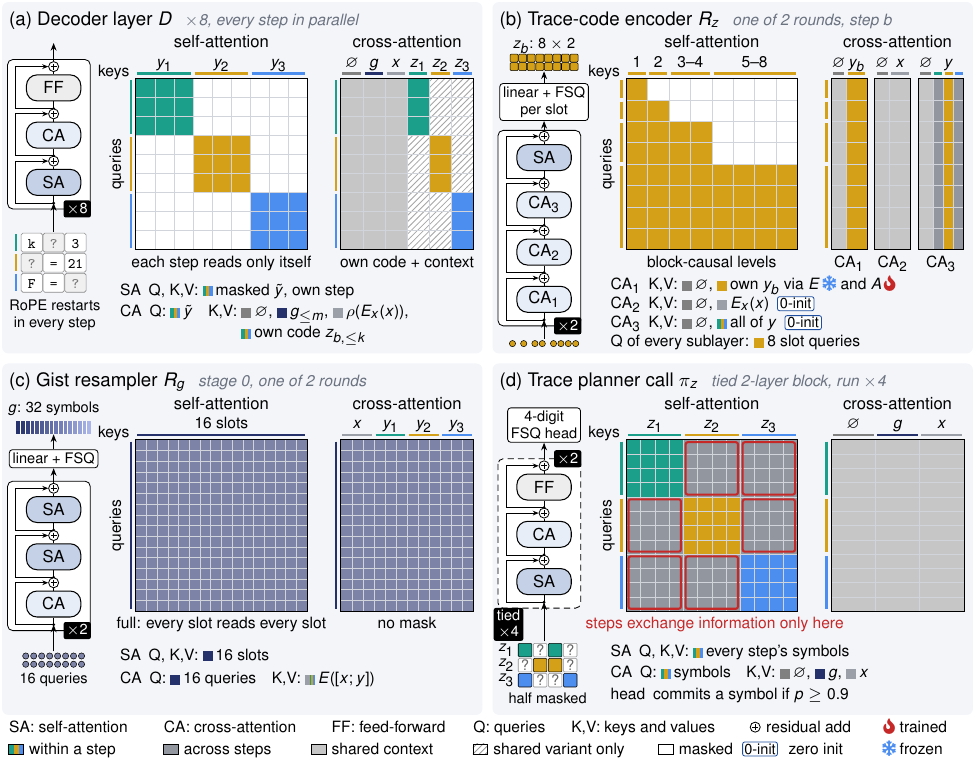}
  \caption{\textbf{Inside every block: what attends to what, in which order, under which mask.} Each card stacks its sublayers on a pre-norm residual rail ($\oplus$): SA self-attention, CA cross-attention, FF the MLP; dark tabs say how often the boxed part repeats. Masks have queries as rows and keys as columns, and colour marks the step; chips name the sources of the queries (Q) and of the keys and values (K,V). \textbf{(a)} A decoder layer reads the masked answer $\tilde{\y}$. Its self-attention is block-diagonal, so a step never reads another step's tokens; its cross-attention reads the null slot $\varnothing$, the gist prefix $\Splan_{\le m}$, the prompt through the reader $\rho$ and the step's own trace code $\C_{b,\le k}$. Hatched cells are read only by the shared variant. \textbf{(b)} One of the 2 rounds of the trace-code encoder $R_{\C}$ for step $b$: its 8 slot queries read the step's own tokens (through the frozen $E$ and the trained adapter $A$), then the prompt, then the whole answer (the last two zero-initialised), and then attend to each other block-causally over the nested levels $\{1\},\{2\},\{3,4\},\{5..8\}$; a per-slot linear map and FSQ give $\C_b$ (8 slots $\times$ 2 symbols). This encoder reads the answer, so it runs only when an answer is encoded. \textbf{(c)} One of the 2 rounds of the gist resampler $R_{\Splan}$: 16 queries read $E([\x;\y])$ with no mask, then pass two full self-attention layers; a linear map and FSQ give the 32 symbols of $\Splan$. \textbf{(d)} One call of the trace planner $\pi_{\C}$, a weight-tied 2-layer block run 4 times over every step's symbols: when the answer is written from the prompt, its self-attention is the only place where steps exchange information (red outlines). Its head commits a symbol when its top probability is at least 0.9. Grid sizes, token values and which tokens or symbols are masked are illustrative.}
  \label{fig:attn}
\end{figure*}

\paragraph{Overview.} \ours{} turns an answer into a \emph{plan} and the plan back into the answer, and learns to write the plan from the prompt. It has three stages, each trained on the frozen output of the one before (\cref{fig:arch}, in full detail \cref{fig:arch-full}).
\begin{enumerate}\setlength\itemsep{0pt}
  \item \emph{Stage 0, gist encoder.} Prompt and answer $\to$ token encoder $E$ $\to$ resampler $R_{\mathbf g}$ $\to$ FSQ $\to$ gist code $\Splan$ (32 symbols). Trained, then frozen.
  \item \emph{Stage 1, trace encoder and decoder.} Each step's tokens $\to$ frozen $E$ $\to$ adapter $A$ $\to$ resampler $R_{\mathbf z}$ (which also reads the prompt and the whole answer) $\to$ FSQ $\to$ trace code $\C_b$ (16 symbols per step). The decoder $D$ reads $\Splan$, the prompt and each step's own $\C_b$ and writes every step in parallel. Trained together by reconstruction, then frozen.
  \item \emph{Stage 2, planners.} The gist planner reads the prompt and writes $\Splan$; the trace planner reads the prompt and $\Splan$ and writes every $\C_b$. Trained to predict the frozen encoders' codes.
\end{enumerate}
During training the plan comes from the encoders, which read the reference answer (\emph{encoded codes}); at inference it comes from the planners, which read only the prompt (\emph{planned codes}), and the encoders are not used.

\paragraph{Notation.} A prompt $\x$ is answered by $\y$, laid out on a grid of $\Reg$ \emph{rows} of $L$ positions. A step is the unit one trace code describes: a derivation step on iGSM, a sentence of a story, a run of 16 tokens of a summary. A row ends where a step ends; a longer step continues on the next row, and unused positions are padding, which the decoder also predicts, so it writes the answer's length too (iGSM $16{\times}40$, TinyStories-Instruct $34{\times}16$, XSum $4{\times}16$). We write $\y_b$ for the tokens of row $b$. The plan has two parts: a \emph{gist code} $\Splan$ for the whole answer and a \emph{trace code} $\C_b$ for every row. Both are made of discrete symbols by finite scalar quantisation \citep{mentzer2024fsq},
\begin{equation}
\label{eq:fsq}
\begin{aligned}
\mathcal{Q}(\mathbf{h}) &= \big(\mathbf{u} + \operatorname{sg}[\operatorname{round}(\mathbf{u}) - \mathbf{u}]\big) \oslash \lfloor \boldsymbol{\ell}/2 \rfloor,\\
\mathbf{u} &= \tfrac{\boldsymbol{\ell}-1}{2} \odot \tanh(\mathbf{h} + \mathbf{s}) - \mathbf{o},
\end{aligned}
\end{equation}
applied to groups of four values with levels $\boldsymbol{\ell} = (8,5,5,5)$; the offset $\mathbf{o}$ ($\tfrac12$ for the even level) and the shift $\mathbf{s}$ centre the grid, and $\operatorname{sg}$ is the stop-gradient, so the rounding passes gradients unchanged. One \emph{symbol} is a point of the resulting grid $\mathcal{C}$ of $8\cdot5\cdot5\cdot5=1{,}000$ points (9.97 bits). Every module is a pre-norm transformer of width 384 with 6 heads.

\subsection{Stage 0: the gist code}
\label{sec:plan}
The gist code is read from prompt and answer together,
\begin{equation}
\label{eq:g}
\Splan = \mathcal{Q}\big(R_{\mathbf g}(E([\x;\y]))\big) \in \mathcal{C}^{16\times 2},
\end{equation}
where $E$ is a 4-layer bidirectional encoder and $R_{\mathbf g}$ a Perceiver resampler \citep{jaegle2021perceiver}: 16 learned queries that cross-attend to $E$'s states and refine themselves by self-attention, twice. $\Splan$ has 32 symbols (319 bits) and is \emph{nested}: a reader is given only its first $m$ slots, $\Splan_{\le m}$, $m\in\{0,1,2,4,8,16\}$, so the code is ordered coarse to fine. It is learned in five phases (phases SA to SE in \cref{fig:arch-full}a), which first take in everything and then keep what reconstruction needs.

\emph{Take in everything.} Phase SA trains $E$ alone by masked language modelling on $[\x;\y]$ ($\mathcal{L}_{\mathrm{mlm}}$). Phase SB freezes a copy $E_T$ of it and asks $\Splan$ to restate what $E_T$ sees in the answer: for every row $b$ and for the whole answer ($b{=}0$), the target $\mathbf{t}_b$ is the first four cosine (DCT) coefficients of $E_T(\y)$ pooled over the slot's positions, standardised, and a small predictor $h$ reads $\Splan$ and outputs $\hat{\mathbf{t}}_b$:
\begin{equation}
\label{eq:sb}
\mathcal{L}_{\mathrm{reg}} = \frac{1}{\Reg+1}\sum_{b=0}^{\Reg} \operatorname{smooth}_{\ell_1}\!\big(\hat{\mathbf{t}}_b, \mathbf{t}_b\big).
\end{equation}
Regression alone lets similar answers share a code, so a contrastive term makes $\Splan$ specific to its answer within a batch of $N$:
\begin{equation}
\label{eq:nce}
\mathcal{L}_{\mathrm{nce}} = -\frac{1}{\Reg+1}\sum_{b=0}^{\Reg}\log\frac{\exp\!\big(\cos(\hat{\mathbf{t}}^{(n)}_b,\mathbf{t}^{(n)}_b)/\tau\big)}{\sum_{n'=1}^{N}\exp\!\big(\cos(\hat{\mathbf{t}}^{(n)}_b,\mathbf{t}^{(n')}_b)/\tau\big)},
\end{equation}
with $\tau=0.1$. InfoNCE lower-bounds the mutual information between $\Splan$ and $E_T$'s view of the answer \citep{oord2018cpc}, so SB fills the 319 bits with whatever best identifies the answer.

\emph{Keep what rebuilds it.} Phase SC trains an auxiliary decoder $D_0$, with the prompt encoder $E_x$ (2 layers), to reconstruct the answer from the frozen code,
\begin{equation}
\label{eq:rec0}
\mathcal{L}_{\mathrm{rec}}^{0} = -\frac{1}{|M|}\sum_{i\in M}\log p_{D_0}\big(y_i \mid \tilde{\y},\ \Splan_{\le m},\ E_x(\x)\big),
\end{equation}
where $\tilde{\y}$ is $\y$ with the positions $M$ masked. Phases SD and SE then let this loss reach $\Splan$, $R_{\mathbf g}$ and $E$ at a tenth of the learning rate while keeping half of the SB objective,
\begin{equation}
\label{eq:stage0}
\mathcal{L}_{\mathrm{SD}} = \mathcal{L}_{\mathrm{rec}}^{0} + \tfrac12\big(\mathcal{L}_{\mathrm{reg}}+\mathcal{L}_{\mathrm{nce}}\big) + \mathcal{L}_{\mathrm{guard}},
\end{equation}
and SE draws the prefix length $m$ at random, which moves the most identifying content into the first slots. There is no rate or KL term: what the code keeps is set by its fixed 319 bits, by reconstruction and by nesting. $\mathcal{L}_{\mathrm{guard}}$ keeps FSQ's inputs from saturating or collapsing (\cref{app:training}). $D_0$ and $h$ are then discarded and $E$, $E_x$, $R_{\mathbf g}$ frozen.

\subsection{Stage 1: trace codes and the decoder, trained together}
\label{sec:stage1}
\paragraph{Trace codes.} The answer's tokens pass through the frozen $E$, run \emph{inside each row}, and one trainable adapter layer $A$. For every slot, a second resampler $R_{\mathbf z}$ with 8 learned queries runs two rounds of cross-attention to its own step, to the prompt and to the whole answer, then self-attention among the 8 queries, block-causal over the nested levels $\{1\},\{2\},\{3,4\},\{5,\dots,8\}$ (\cref{fig:attn}b):
\begin{equation}
\label{eq:z}
\begin{aligned}
\C_b &= \mathcal{Q}\big(R_{\mathbf z}(A(E(\y_b));\ E_x(\x),\ A(E(\y)))\big)\\
&\in \mathcal{C}^{8\times 2}.
\end{aligned}
\end{equation}
Each slot has its own projection and FSQ, so one slot is 2 symbols (19.9 bits). The cross-attentions to the prompt and to the whole answer start with zero output projections: at initialisation $\C_b$ describes its own step only, and context enters only where reconstruction pays for it.

\paragraph{The decoder.} The decoder $D$ is an 8-layer transformer over the $\Reg{\times}L$ grid. Its self-attention is block-diagonal over rows, so a position attends only to its own step and all steps are written in the same calls. Each layer cross-attends to a memory of $\Splan_{\le m}$, the prompt (as $E_x(\x)$ refined by a trainable 4-layer reader $\rho$) and the first $\kslots$ slots of its own trace code; $\kslots$ is the \emph{code depth}. In the \emph{shared} variant every step also reads every other step's trace code, tagged with its slot index: a change of attention mask, with no new parameters and no new bits. The main model is the \emph{local} decoder, in which a step reads only its own trace code.

\paragraph{Objective.} $R_{\mathbf z}$, $A$, $\rho$ and $D$ are trained together by masked reconstruction:
\begin{equation}
\label{eq:stage1-full}
\begin{aligned}
\mathcal{L}_{\mathrm{rec}} = \mathbb{E}_{m,\kslots,M}\Big[-\frac{1}{|M|}\sum_{i\in M}\log p_{D}\big(y_i \,\big|\, &\tilde{\y},\ \operatorname{sg}[\Splan_{\le m}],\\
&\C_{b(i),\le\kslots},\ \x\big)\Big],
\end{aligned}
\end{equation}
where $b(i)$ is the row of position $i$, $M$ is drawn from four masking patterns (everything, whole steps, a random fraction, one span per step) and $\kslots\in\{0,1,2,4,8\}$, $m$ are drawn per example, so one model is read at every code size. The gradient reaches $\C_b$ only through $D$ and FSQ; it stops at $E$, $E_x$ and $\Splan$. Because $D$ is already given $\Splan$ and the prompt, minimising \cref{eq:stage1} rewards a trace code only for information about its step that $\Splan$ and $\x$ do not supply, the conditional information $I(\C_b;\y_b\mid\Splan,\x)$ up to its capacity; rows with $\kslots{=}0$ teach $D$ the step it writes with no trace code. There is no codebook, commitment or rate term; $\mathcal{L}_{\mathrm{guard}}$ is added as in stage 0.

\paragraph{Decoding.} Given a plan, $D$ starts from an all-masked grid and, in every call and every step, commits the masked positions whose top probability is at least $0.1$ (at most $L/4$ per step per call, the most confident one always). From the codes of the reference answer this takes 5--8 calls.

\paragraph{Why these components, in this order.} Each choice was settled by a measurement (\cref{app:history}). The gist code is trained in its own stage because, trained end to end with a decoder, it collapsed to a handful of distinct codes; regression targets with a contrastive term kept all of its slots in use. Codes follow steps because, once trace codes exist, rows need 4 code slots where fixed chunks need 8 and still leave four in five number tokens away from the start of their step. The trace-code encoder reads its own step first and the prompt and whole answer through zero-initialised cross-attention because, on a controlled free-choice task, this beat a purely local encoder by 4--8 points of fully correct answers. Slots are nested and block-causal so that one model serves every code size, and each slot has its own projection because a shared one produced duplicate codes. The decoder's self-attention stays inside each step so that all steps are written in the same calls and each trace code remains a separable decision; the shared variant restores the cross-step consistency this costs.

\subsection{Stage 2: planners that write the plan from the prompt}
\label{sec:priors}
With stages 0 and 1 frozen, the encoders turn every training answer into its plan, and two planners learn to predict that plan from the prompt alone. They are the only components used at inference besides the decoder.

\paragraph{Gist planner $\pi_{\mathbf g}(\Splan\mid\x)$} (17.2M parameters): a 4-layer transformer over the 32 symbols of $\Splan$ that reads the prompt through its own 4-layer reader and predicts the symbols in six slot groups $G_1,\dots,G_6 = \{1\},\{2\},\{3,4\},\{5..8\},\{9..12\},\{13..16\}$, one group per call (each symbol's four FSQ digits in order). Its loss is the exact negative log-likelihood
\begin{equation}
\label{eq:priorg}
\mathcal{L}_{\mathbf g} = -\sum_{j=1}^{6}\log\pi_{\mathbf g}\big(\Splan_{G_j}\mid \Splan_{G_{<j}},\ \x\big).
\end{equation}

\paragraph{Trace planner $\pi_{\mathbf z}(\C\mid\Splan,\x)$} (12.5M): one token per symbol of the first $\kslots^*{=}4$ slots of every trace code ($\Reg{\times}4{\times}2$ symbols; 128 on iGSM). A weight-tied 2-layer block, applied 4 times per call, runs bidirectional self-attention over all symbols (\cref{fig:attn}d), the only place where steps exchange information, and cross-attends to $\Splan$ and the prompt. It is trained with the masked diffusion bound \citep{sahoo2024mdlm},
\begin{equation}
\label{eq:priorz}
\begin{aligned}
\mathcal{L}_{\mathbf z} &= \mathbb{E}_{t\sim\mathcal{U}(0,1)}\Big[\frac1t\sum_{j\in M_t} -\log\pi_{\mathbf z}\big(z_j \mid \C_{\setminus M_t},\Splan,\x\big)\Big]\\
&\ge -\log\pi_{\mathbf z}(\C\mid\Splan,\x),
\end{aligned}
\end{equation}
where $M_t$ masks each symbol with probability $t$. It writes in parallel rounds: every masked symbol whose top probability is at least $0.9$ is committed; if none is, up to four of the most confident symbols that do not attend to each other are sampled.

\paragraph{Inference and cost.} From the prompt alone, the system runs the gist planner (6 calls), the trace planner (until every symbol is committed) and the decoder. Its \emph{rate} is the bits the planners need to write the plan, $R = (\mathcal{L}_{\mathbf g}+\mathcal{L}_{\mathbf z})/\ln 2$ per answer, an upper bound on $-\log_2 p(\Splan,\C\mid\x)$.

\subsection{Generation paradigms}
\label{app:paradigms}
\begin{figure*}[t]
  \centering
  \includegraphics[width=\textwidth]{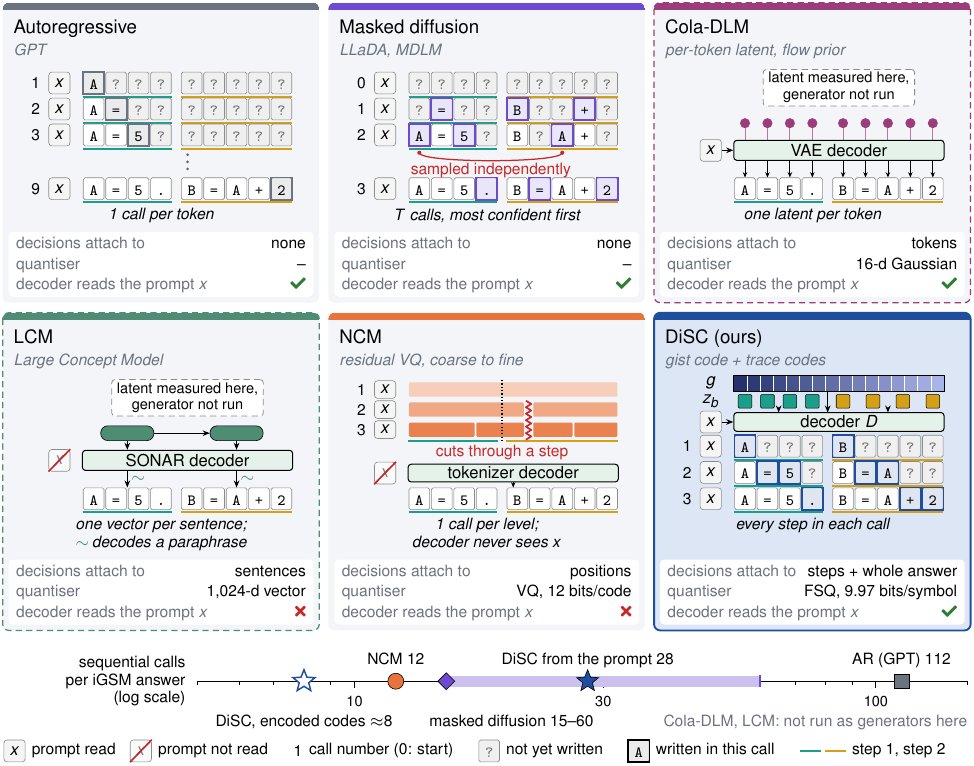}
  \caption{\textbf{Six ways to write an answer differ in what their decisions attach to, in who reads the prompt, and in how many calls they take.} Top (illustrative): the same two-step answer in every column (step 1 ``A = 5 .'', step 2 ``B = A + 2''; coloured underlines mark the steps, numerals count calls). \emph{Autoregressive} decoding writes one token per call. \emph{Masked diffusion} commits the most confident tokens of both steps in each call; tokens committed together, such as the two A's, are sampled independently. \emph{Cola-DLM} keeps one continuous latent per token, and a \emph{Large Concept Model} (LCM) one SONAR vector per sentence, which decodes to a paraphrase; dashed frames mark that we measure these two latents and do not run their generators. \emph{NCM} writes one level of residual-VQ codes per call over runs of positions (three of its twelve levels drawn), so a code can end inside a step (zigzag; the dotted line is the step boundary), and its tokenizer decoder never sees the prompt $\x$. \emph{\ours{}} has a gist code $\Splan$ for the whole answer and one trace code per step; its decoder reads $\x$, $\Splan$ and each step's own code and writes every step in each call. Middle: what the decisions attach to, the quantiser, and whether the decoder reads $\x$. Bottom: sequential calls per iGSM answer (\cref{tab:prompt}, log scale): GPT \igsmCallsGpt{}; masked diffusion \igsmCallsLlada{} with LLaDA's decoder and 15--60 with MDLM's sampler; NCM \igsmCallsNcm{}, one per level; \ours{} \igsmCallsOurs{} from the prompt and about 8 from encoded codes.}
  \label{fig:paradigms}
\end{figure*}

\Cref{fig:paradigms} compares six ways to generate an answer; the episodic-memory layout that motivated \ours{} is in \cref{fig:analogy} (\cref{sec:method}).

\subsection{Task families and task scores}
\label{app:families}
\Cref{tab:families} lists the three tasks, the family of language tasks each stands for, the unit one trace code describes, and the task score used everywhere in the paper.
\begin{table*}[!htbp]
  \caption{\textbf{Three classes of conditional generation, ordered by how much of the answer the prompt determines, each with its task score.} Each task stands for a broad family of language tasks \citep{gatt2018survey}; a step is the unit one trace code describes. The task score is the task's standard measure on a 0--100 scale. The last row is measured: the share of the gist code's bits that the gist planner recovers from the prompt, from its cross-entropy with and without the prompt (\cref{app:budget}); it describes the planner, not how much the prompt determines (\cref{sec:prompt}).}
  \label{tab:families}
  \centering\small
  \begin{tabular}{@{}p{0.17\textwidth}p{0.25\textwidth}p{0.25\textwidth}p{0.25\textwidth}@{}}
    \toprule
    & \textbf{iGSM} (closed) & \textbf{TinyStories-Instruct} (constrained) & \textbf{XSum} (open) \\
    \midrule
    the task & write the step-by-step solution of a grade-school math problem & write a short story that follows an instruction (features, required words, one given sentence) & write a one-sentence summary of a BBC article \\
    family & multi-step reasoning: the answer is a derivation & instruction following, constrained open-ended generation & abstractive summarisation of a long input \\
    same family & math word problems \citep{cobbe2021training}, derivations, code & controllable story writing, lexical constraints \citep{lin2020commongen} & news and dialogue summarisation \citep{hermann2015teaching} \\
    the prompt fixes & every value; the variable letters are open & the required words, features and one sentence; the plot is open & the topic; which facts to state, and how, is open \\
    one step & one derivation step & one story sentence & the summary, cut into runs of 16 tokens \\
    task score & \emph{solution accuracy}: the final value is right and every written step defines a quantity of the problem with its right value, from quantities defined before it & \emph{constraint accuracy}: every required word appears (inflections allowed), on the 239 dev prompts that require words; prompt-level, as in IFEval \citep{zhou2023ifeval} & \emph{ROUGE-L} F1 against the reference summary \citep{lin2004rouge} \\
    gist planner recovers & \igsmGResolvedPct\% of the gist code (\igsmGBitsUncond{} $\to$ \igsmGBitsCond{} bits) & \tsiGResolvedPct\% (\tsiGBitsUncond{} $\to$ \tsiGBitsCond{} bits) & \xsumGResolvedPct\% (\xsumGBitsUncond{} $\to$ \xsumGBitsCond{} bits) \\
    \bottomrule
  \end{tabular}
\end{table*}

\section{The memory analogy in detail}
\label{app:analogy}
The five links of \cref{fig:analogy}, with what each suggests and where it is measured:
\begin{itemize}\setlength\itemsep{2pt}
  \item[(i)] \emph{Cut into events.} People divide an experience into events \citep{zacks2007event,baldassano2017discovering}; \ours{} divides an answer into steps. If the cut matters, codes laid over steps should keep more of the answer than codes over fixed chunks. Without a gist code, step regions recover \igsmDtwobEnd{} of derivations and position chunks \igsmDtwoEnd{}; on stories the two tie (\cref{sec:steps}).
  \item[(ii)] \emph{Encode the whole episode.} An episode is stored as one whole and consolidated later \citep{mcclelland1995there,spens2024generative}, and similar episodes receive distinct codes \citep{yassa2011pattern}. The gist code learns to restate what a pretrained encoder sees in the whole answer, with a contrastive term that keeps similar answers apart.
  \item[(iii)] \emph{Keep the gist.} The gist outlasts the details \citep{reyna1995fuzzy,brainerd2002fuzzy}. The nested gist code puts what identifies an answer into its first slots.
  \item[(iv)] \emph{Keep what the schema does not predict.} A trace holds above all what a schema does not predict \citep{vankesteren2012schema}. A trace code helps the decoder only with what the gist code and the prompt leave open about its step (\cref{eq:stage1}).
  \item[(v)] \emph{One system rebuilds remembered and imagined events.} A trace is an index that cortex completes into the event \citep{teyler1986hippocampal,teyler2007hippocampal}, and the same system imagines new events \citep{schacter2007cognitive}. One decoder writes from encoded and from planned codes, with the prompt as the cue. On TinyStories-Instruct, a sentence whose trace code is swapped follows the donor in \tsiEoneOursFollow{} of pairs; the other sentences stay the same by construction (\cref{sec:decisions}).
\end{itemize}
Links (ii), (iii) and (iv) describe how the codes are trained and make no prediction that we test. The analogy stops in three places. Recall runs event by event, while our decoder writes all steps in the same calls; biological traces are sparse ensembles of neurons, ours are FSQ symbols of fixed capacity; and memory interleaves encoding and consolidation over a lifetime, while our stages run once, in order. Our gist code also differs from the gist tokens of \citet{mu2023gist}, which compress a prompt for reuse: ours summarises the answer and is generated.

\section{Notation and glossary}
\label{app:glossary}
\Cref{tab:glossary} lists the notation and the terms the paper uses.
\begin{table}[!htbp]
  \caption{Notation and glossary.}
  \label{tab:glossary}
  \centering\small
  \begin{tabular}{@{}lp{0.70\textwidth}@{}}
    \toprule
    term & meaning \\
    \midrule
    $\x$, $\y$ & prompt, answer \\
    step & the unit one trace code describes: an iGSM derivation step, a story sentence, a 16-token run of a summary \\
    row & one row of the answer grid, aligned to a step; $\Reg$ rows of $L$ positions \\
    plan & the gist code together with the trace codes: the whole latent of \ours{} (Discrete Step Codes) \\
    gist code $\Splan$ & discrete code of the whole answer: 16 slots $\times$ 2 FSQ symbols = 32 symbols (319 bits); readers see its first $m$ slots \\
    trace code $\C_b$ & discrete code of step $b$: 8 slots $\times$ 2 FSQ symbols \\
    code depth $\kslots$ & number of slots of each trace code the decoder reads \\
    FSQ symbol & four scalars quantised to levels $(8,5,5,5)$: 1{,}000 values, 9.97 bits \\
    decoder $D$ & writes every step in parallel: self-attention inside each step, cross-attention to the codes and the prompt \\
    local / shared decoder & each step reads only its own trace code (local, the main model) or every trace code (shared; same parameters, same bits) \\
    gist / trace planner & $\pi_{\mathbf g}(\Splan\mid\x)$ and $\pi_{\mathbf z}(\C\mid\Splan,\x)$, the stage-2 models that write the plan from the prompt at inference \\
    encoded codes & the codes the encoders produce from the reference answer (an upper bound for any planner) \\
    planned codes & the codes the planners write from the prompt \\
    capacity & bits needed to write a latent down: symbols $\times\log_2$ alphabet (ours 9.97, NCM 12) \\
    rate & cross-entropy, in bits per answer, of the prompt-conditioned model over what it generates (planners: the codes; token models: their own answer) \\
    sequential calls & forward passes that must run one after another to produce one answer \\
    task score & the task's standard measure, 0--100: solution accuracy (iGSM), constraint accuracy (TinyStories-Instruct), ROUGE-L F1 (XSum) \\
    solution accuracy & iGSM: the final value is right and every written step defines a quantity of the problem with its right value, from quantities defined before it \\
    constraint accuracy & TinyStories-Instruct: every required word appears (inflections allowed), on the 239 word-prompted dev rows \\
    
    step regions / position chunks & our trace encoder and decoder with no gist code, the codes laid over steps or over fixed runs of positions \\
    prompt-blind \ours & our stage 1 with one constant token in place of the prompt in every encoder and in the decoder \\
    \bottomrule
  \end{tabular}
\end{table}

\section{Architecture}
\label{app:arch}
\label{app:method}
\Cref{tab:arch} lists every module. All are pre-norm transformer layers of width 384 with 6 heads and MLP ratio 4; parameter counts are for iGSM (vocabulary 4{,}096; TinyStories-Instruct and XSum use 8{,}192 tokens, which changes only the embeddings and output head).
\begin{table}[!htbp]
  \caption{Every module of our system (iGSM). Stage 1 trains 45.2M parameters (trace-code encoder, decoder, reader, embeddings).}
  \label{tab:arch}
  \centering\small
  \begin{tabular}{@{}p{0.18\textwidth}p{0.33\textwidth}rp{0.17\textwidth}p{0.12\textwidth}@{}}
    \toprule
    module & structure & parameters & reads & trained in \\
    \midrule
    $E$ (gist encoder) & 4 bidirectional layers + embeddings & 7.1M + 3.4M & $[\x;\y]$ & stage 0; frozen after \\
    gist resampler $R_{\mathbf g}$ & Perceiver: 16 queries; 2 rounds of (cross-attention + 2 self-attention layers) & 10.6M & $E$'s states & stage 0; frozen after \\
    gist-code FSQ & linear $384\to 8$ per slot, FSQ $2\times(8,5,5,5)$, linear $8\to384$ & 7k & resampler & stage 0; frozen after \\
    feature predictor $h$ & 2 decoder layers, $\Reg{+}1$ queries over $\Splan$, linear to $4\times 384$ & -- & $\Splan$ & stage 0; discarded \\
    auxiliary decoder $D_0$ & same shape as the decoder $D$ & -- & masked $\y$; $\Splan_{\le m}$, $E_x(\x)$ & stage 0; discarded \\
    $E_x$ (prompt encoder) & 2 bidirectional layers + embeddings & 3.5M + 1.8M & $\x$ & stage 0; frozen after \\
    trace-code encoder ($A$, $R_{\mathbf z}$) & adapter layer $A$; 8 slot queries; 2 rounds of (3 cross-attentions + block-causal slot self-attention); per-slot FSQ & 16.0M & own sentence, $E_x(\x)$, whole $\y$ & stage 1 \\
    decoder $D$ & 8 layers, step-local self-attention + cross-attention to memory & 18.9M & masked grid; $\Splan_{\le m}$, prompt, $\C_{b,\le\kslots}$ & stage 1 \\
    prompt reader $\rho$ & 4 bidirectional layers over $E_x$'s states (identity at initialisation) & 7.1M & $E_x(\x)$ & stage 1 \\
    decoder embeddings and head & token, row, in-row position tables; output head & 3.2M & -- & stage 1 \\
    gist planner $\pi_{\mathbf g}$ & 4 decoder layers over 65 tokens + its own 4-layer reader; 6 grouped calls & 17.2M & $E_x(\x)$ & stage 2 \\
    trace planner $\pi_{\mathbf z}$ & weight-tied 2-layer block $\times 4$ per call + its own reader & 12.5M & $\Splan$, $E_x(\x)$ & stage 2 \\
    \bottomrule
  \end{tabular}
\end{table}

\paragraph{Masks.} The decoder's self-attention is block-diagonal over rows with rotary positions inside each row; its memory mask routes a row's own first $\kslots$ code slots (shared decoder: every row's, each tagged with a row embedding) and the first $m$ slots of the gist code. The trace-code encoder's frozen $E$ is run with a step-local mask, so its token states depend on their own row only; the three cross-attentions read, respectively, the row's adapter states, the prompt, and every answer token. The slot self-attention is block-causal over the nested levels $\{1\},\{2\},\{3,4\},\{5..8\}$.

\section{Training}
\label{app:training}
\paragraph{Stage 0 (gist encoder), five phases, 30{,}000 updates in all, the same recipe on every task.} SA (7{,}500): masked language modelling of $E$ (15\% of answer tokens, 80/10/10 replacement; the prompt dropped for half the batch). SB (5{,}000): the resampler and FSQ regress the first four DCT coefficients of a frozen copy of $E$'s states pooled per row and over the answer, standardised, with smooth-$L_1$ + InfoNCE (temperature 0.1) + FSQ floor and range guards. SC (5{,}000): an auxiliary masked decoder and $E_x$ trained on frozen $\Splan$. SD (5{,}000): everything at $0.1\times$ the learning rate; the auxiliary decoder's cross-entropy plus $0.5\times$(regression + InfoNCE). SE (7{,}500): SD with nested $m$.
\paragraph{Stage 1 and stage 2.} \Cref{tab:hparams} lists the settings every stage-1 run, planner and same-footing baseline shares.
\begin{table}[!htbp]
  \caption{Training and decoding settings shared by every stage-1 run, planner and same-footing baseline.}
  \label{tab:hparams}
  \centering\small
  \begin{tabular}{@{}p{0.2\textwidth}p{0.76\textwidth}@{}}
    \toprule
    setting & value \\
    \midrule
    optimiser & AdamW, $\beta=(0.9, 0.95)$, weight decay 0.01 on matrices \\
    learning rate & $3\cdot10^{-4}$, warm-up, constant until the development loss levels off, then a decay over a further 20\% of the updates \\
    batch & 64 \\
    stopping rule & best dev loss of the last 6{,}000 updates within 1\% of the best before them, after at least one pass; cap 100{,}000--200{,}000 updates \\
    stage-1 masks & corrupt4: $\tfrac14$ all masked, $\tfrac14$ whole rows, $\tfrac14$ random fraction, $\tfrac14$ one span per row (30--90\% of $L$) \\
    $\kslots$ distribution & $\{0,1,2,4,8\}$ with $(.10,.15,.20,.25,.30)$ \\
    $m$ distribution & $\{0,1,2,4,8,16\}$ with $(.10,.15,.15,.20,.20,.20)$ \\
    FSQ guards & variance floor (1.0), range penalty (1.0), decorrelation (0.04) on pre-quantisation values \\
    gist planner & exact cross-entropy on cached posterior $\Splan$; prompt dropped in 15\% of rows \\
    trace planner & masked-diffusion bound, mask level $t\sim U(0,1)$, weight $1/t$; prompt dropped in 15\% of rows; $\kslots^*=4$ \\
    decoder commits & per row and call: commit masked positions with top probability $\ge 0.1$, at most $L/4$, the most confident always \\
    trace-planner commits & commit symbols with top probability $\ge 0.9$; if none, sample up to 4 mutually non-attending ones \\
    precision & bfloat16 autocast \\
    \bottomrule
  \end{tabular}
\end{table}

\section{Tasks, layouts and judges}
\label{app:tasks}
\begin{table}[!htbp]
  \caption{Tasks. Caps are the 99.5th percentile of training lengths (rows above a cap are dropped; XSum articles are truncated). Our stage 1 drops TinyStories-Instruct stories that do not fit the sentence grid (0.95\%). Every reading uses the same 384 dev rows per task (seed 20261121); the sealed test sets are unopened.}
  \label{tab:tasks}
  \centering\small
  \resizebox{\textwidth}{!}{\begin{tabular}{@{}lrrrrrll@{}}
    \toprule
    task & train rows & dev rows & prompt cap & answer cap & grid $\Reg\times L$ & tokenizer & task score \\
    \midrule
    iGSM & 2{,}936{,}127 & 50{,}054 & 576 & 352 & $16\times 40$ & 4{,}096 (task) & solution accuracy \\
    TinyStories-Instruct & 2{,}278{,}231 & 11{,}500 & 128 & 320 & $34\times 16$ & 8{,}192 BPE & constraint accuracy \\
    XSum & 202{,}501 & 11{,}238 & 608 & 64 & $4\times 16$ & 8{,}192 BPE & ROUGE-L \\
    \bottomrule
  \end{tabular}}
\end{table}
\paragraph{Task scores.} \emph{iGSM, solution accuracy}: a parser replays every written step against the problem's dependency graph; a step is valid if it defines a quantity of the problem with its right value using only quantities defined before it, and an answer counts if its final value is right and every step is valid or a correct but unneeded definition (no wrong, undefined, invented, repeated or malformed step). \emph{TinyStories-Instruct, constraint accuracy}: the share of the 239 word-prompted dev stories (of 384) that use every required word, inflections allowed; this is IFEval's prompt-level accuracy \citep{zhou2023ifeval} for a lexical constraint, and the all-or-nothing form of CommonGen's concept coverage \citep{lin2020commongen}. Our judge also records per-word rates, dialogue when asked, proper endings and repeated spans. \emph{XSum, ROUGE-L}: F1 with stemming against the single reference \citep{lin2004rouge}; ROUGE-1/2 are reported beside it.

\section{Baselines}
\label{app:baselines}
\paragraph{NCM.} Its released code, at its published TinyStories model sizes and numbers of updates, with our batch size of 64 instead of its 4{,}096 (tokenizer) and 2{,}048 (generator), so it sees between a thirty-second and a sixty-fourth of the sequences of its paper: a multiscale residual VQ tokenizer (embedding-lookup encoder, one decoder block, width 384, 12 levels whose lengths grow from 1 to the answer canvas, 4{,}096-entry EMA codebooks, commitment 0.25, nested level dropout; nine levels on the shorter XSum answers) trained for 30{,}000 updates and read at its best development checkpoint (5{,}000 updates on iGSM, where at this batch size the tokenizer degrades later on; 29{,}000 on TinyStories-Instruct; 28{,}000 on XSum), and an 88.9M prefix-conditioned generator (88.0M on XSum) (12 blocks $\times$ 768) trained for 50{,}000 updates on code cross-entropy with input-code corruption, greedy level-by-level decoding (12 calls; 9 on XSum) followed by the tokenizer's decoder. Its decoder does not read the prompt, by design.
\paragraph{Masked diffusion (LLaDA-style).} A 14-layer, width-512 bidirectional transformer over $[\x;\text{masked }\y]$, trained with LLaDA's masked objective (weight $1/t$); decoded with confidence commits ($\tau=0.1$) and with MDLM's ancestral sampler at 15, 30 and 60 steps (\cref{tab:mdlm}).
\paragraph{GPT and AR (same footing).} A GPT of the masked diffusion model's shape, and our decoder's backbone with causal attention, both greedy.
\paragraph{Flat masked model.} Our decoder and prompt reader with full self-attention over the answer and no latent, decoded with our rule.
\paragraph{Step regions and position chunks.} Our trace-code encoder and decoder without a gist code, with rows that are the answer's steps or fixed chunks of 22 positions (iGSM, $16\times22$), trained exactly as stage 1. Random segments, told boundaries and overlapping chunks (\cref{sec:setup}) change only the layout or what the decoder is given.
\paragraph{Prompt-blind \ours.} Our stage 1 with the prompt replaced by one constant token in the gist encoder, the trace-code encoder and the decoder; same data, schedule and seed (XSum: 48.3M trainable parameters, plateau at 51{,}600 updates).

\section{Bit accounting}
\label{app:bits}
Ours: $(32\,[\text{if } \Splan] + 2\kslots\Reg)\times 9.97$ bits. iGSM ($\Reg{=}16$): $\Splan$ 319; $\Splan{+}1$ slot 638; $\Splan{+}2$ 957; $\Splan{+}4$ 1{,}595; $\Splan{+}8$ 2{,}871. TinyStories-Instruct ($\Reg{=}34$): 319; 997; 1{,}675; 3{,}030; 5{,}742. XSum ($\Reg{=}4$): 319; 399; 478; 638; 957. NCM: $12\times$ the number of codes in the levels kept (iGSM level lengths $1,22,44,\dots,352$, cumulative 1{,}761 codes = 21{,}132 bits at 12 levels). Both counts are capacities; \cref{tab:compression,tab:exact,tab:recon-rouge} and \cref{fig:recon-bits} use them, and the main text counts every latent by its entropy-coded size (\cref{app:plans}).

\paragraph{What the entropy-coded bits include.} Our decoder starts from a blank grid and writes the pad token that ends each step, so where steps end, and how many there are, is decoded from the codes and counted in our bits; coded alone, the step lengths are worth \igsmPlBoundBits{}, \tsiPlBoundBits{} and \xsumPlBoundBits{} bits per answer (\igsmPlBoundPct\%, \tsiPlBoundPct\% and \xsumPlBoundPct\% of ours). Cola-DLM's decoder is told the token count by its number of latents and SONAR's the sentence count by its number of vectors; charging them would move no ratio by more than 1\%. With no latent at all, our decoder reconstructs \igsmZero{}, \tsiZero{} and ROUGE-L \xsumZero{}, so the prompt alone does not explain our side. Every latent here except the per-step VAE on iGSM is larger than the answer's own tokens under a plain token-frequency code (\igsmPlTextBits{} bits per iGSM answer, lossless): the comparison is between latents, not against storing the text.

\section{Every concept latent on one rate axis}
\label{app:plans}
The main text measures every latent by its entropy-coded size (\cref{sec:measure}), because capacity, the number of symbols times the log of their alphabet, counts what a latent could hold rather than what it holds. This section gives the protocol, the recipe of the latents trained for rate, and the ratios at other depths of our codes.

\paragraph{Protocol.} Every family is decoded from the encoding of the reference answer and scored with the same judge on the same 384 dev answers per task (iGSM solution accuracy, TinyStories-Instruct constraint accuracy, XSum ROUGE-L). The rate is the code length an entropy coder spends on the dev answers with one symbol table per slot, fitted on 2{,}048 training answers with add-one-half smoothing; an unseen symbol costs an escape plus the log of the alphabet size. Slots are our gist symbols and our trace-code slots (shared across steps), NCM's levels, and one dimension of a continuous latent (shared across tokens or sentences). Continuous latents (Cola-DLM's posterior means, SONAR's sentence embeddings) are quantised per dimension at uniform steps. Cola-DLM encodes prompt and answer as one sequence, and its decoder reads the prompt's latents unquantised, as in its own generation code; only the answer's latents are quantised and counted. Each quantisation step gives one point of the rate curve, and the bits needed for our score are interpolated log-linearly between the two points that bracket it.

\paragraph{Latents trained for rate (\cref{sec:bits}).} Both follow Cola-DLM's VAE recipe: a causal encoder of 4 blocks and a decoder of 4 blocks at width 576, a Gaussian posterior whose mean is layer-normalised, prior $\mathcal N(0,I)$, a KL term weighted by $\beta$, a 15\% masking loss on the encoder input, and the stopping rule of our other runs. The decoder reads only the latents and writes every token in one call. The per-token version keeps one 16-dimensional latent per token (\igsmPlVaeParamsM{}M parameters on iGSM, \tsiPlVaeParamsM{}M on TinyStories-Instruct and XSum); the per-step version keeps one 256-dimensional latent per step, read from the encoder state at the step's last token (\igsmPlStepVaeParamsM{}M on iGSM, \xsumPlStepVaeParamsM{}M on XSum). Both are read like the released model, with the quantisation steps extended to 3 and 4 so that their low-rate end is measured; the per-step version is charged its step lengths, coded with the same tables as ours. We do not use the KL as the rate: with a layer-normalised mean, the KL's mean term is half the latent width in nats per latent (184.7 bits per step for the per-step version) unless the encoder collapses the mean, so on iGSM the per-step version sits at that value for both KL weights and the KL does not show what the latent carries. For completeness, at its own operating point the per-token VAE ($\beta=0.1$) has a KL rate, the ideal cost of sending a posterior sample with bits-back coding, of \igsmPlVaeKlBits{}, \tsiPlVaeKlBits{} and \xsumPlVaeKlBits{} bits on iGSM, TinyStories-Instruct and XSum (\igsmPlVaeKlRatio, \tsiPlVaeKlRatio{} and \xsumPlVaeKlRatio{} times our bits), and scores \igsmPlVaeKlScore, \tsiPlVaeKlScore{} and \xsumPlVaeKlScore{} there, above our score on each task. Counted this way too, it needs more bits than our codes on iGSM and stories and fewer on XSum.

\begin{table*}[!htbp]
  \caption{\textbf{Bits each latent needs to reach our score, as a multiple of our bits, with our codes read at depths 2, 4 and 8.} Each column uses the score of our codes at that depth as the target; the main text uses depth 4. ``$\le$'': the smallest measured size already scores above ours; ``--'': not reached at any measured size. The lossless token code always scores above every target, so its entry is its size over ours.}
  \label{tab:depth-ratios}
  \centering\small
  \input{tables/tab_depth_ratios}
\end{table*}
The ratios depend on the depth at which our codes are read (\cref{tab:depth-ratios}): NCM needs more bits than ours at every depth on every task. Once our codes are read at depth 8, where our score is higher and our curve flatter, the VAEs trained for rate need fewer bits than ours on stories too, and Cola-DLM's released VAE does on summaries.

\section{Additional results}
\label{app:results}

\subsection{All readings over the full range}
\label{app:full}
\begin{figure}[!htbp]
  \centering
  \includegraphics[width=\textwidth]{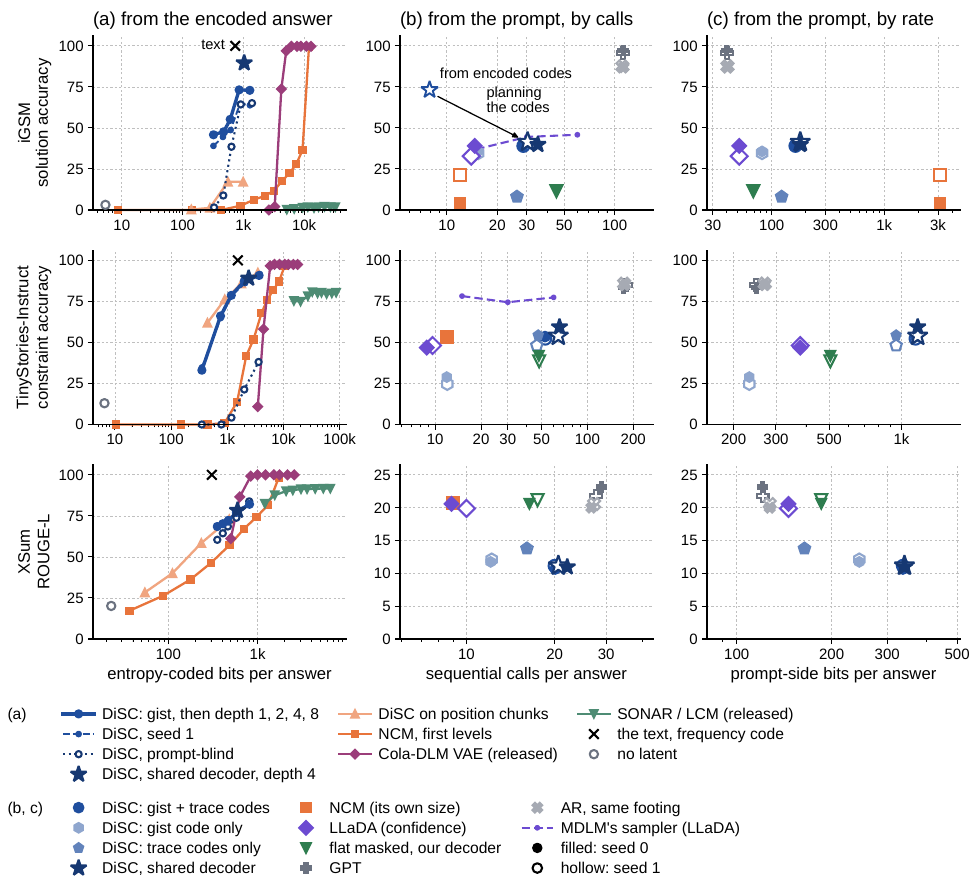}
  \caption{\textbf{Every reading over the full range} (the main-text \cref{fig:bits,fig:prompt} show the essentials). Every system and every level, including NCM's codes beyond our largest latent (there its last levels are one code per token) and the systems that need more calls or prompt-side bits than ours.}
  \label{fig:snapshot-full}
\end{figure}

\Cref{fig:snapshot-full} extends \cref{fig:bits,fig:prompt} to every size and every system.

\subsection{Reconstruction at matched size}
\label{app:compression}
\Cref{tab:compression} lists the reconstructions at matched capacity and the bits NCM needs to reach our score.
\begin{table}[!htbp]
  \caption{\textbf{Reconstruction from the encoded codes of the reference answer, at matched size}: task score (0--100; iGSM solution accuracy, TinyStories-Instruct constraint accuracy, XSum ROUGE-L), 384 dev rows. NCM rows are the levels nearest in bits; ``bits to reach ours'' interpolates NCM's measured levels. $^\dagger$no gist code: position chunks is a control trained without one (seed 0 of its own); \ours{} without its gist code is our seed-1 model read without it. The step-region control of \cref{sec:steps}, also trained without a gist code, solves \igsmDtwobEnd.}
  \label{tab:compression}
  \centering\small
  \input{tables/tab_compression}
\end{table}

\subsection{Exact and ROUGE reconstruction}
\label{app:exact}
\begin{figure}[!htbp]
  \centering
  \includegraphics[width=\textwidth]{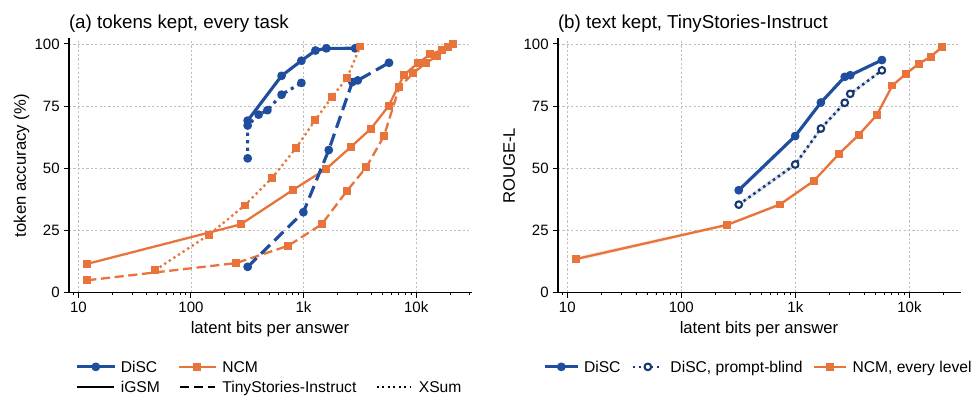}
  \caption{\textbf{Our reconstructions keep more of the answer's tokens per bit than NCM's from about 1\,kbit on, and on TinyStories-Instruct they keep more of the text with or without the prompt.} \Cref{tab:exact,tab:recon-rouge} as curves, from the encoded codes of the reference answer. \textbf{(a)} Token accuracy against latent bits; colour is the system (ours: the gist code, then trace codes of depth 1, 2, 4, 8; NCM: its levels), line style the task. On TinyStories-Instruct the two are level at the smallest size. \textbf{(b)} ROUGE-L of the reconstruction on TinyStories-Instruct for our model, the prompt-blind variant (no prompt in any encoder or in the decoder) and NCM's levels, with bootstrap 95\% bands; NCM needs \tsiRecRougeNcmRatio$\times$ our bits and \tsiBlindRougeNcmRatio$\times$ the prompt-blind model's bits for the same ROUGE-L at depth 4.}
  \label{fig:recon-bits}
\end{figure}

\Cref{tab:exact} adds token accuracy and exact match, \cref{tab:recon-rouge} the ROUGE of the reconstructions on TinyStories-Instruct, and \cref{fig:recon-bits} draws both as curves.
\begin{table}[!htbp]
  \caption{Token accuracy, exact match and the task score of the reconstruction at every latent size; ours (local decoder, seed 0) and NCM's tokenizer at its levels. Only NCM's full code is near-lossless; ours is lossy and keeps the task. Per bit, our token accuracy is also higher (iGSM \igsmTokOurs{} at 1{,}595 bits against NCM's \igsmTokNcm{} at 1{,}596; TinyStories-Instruct \tsiTokOurs{} at 3{,}030 against \tsiTokNcm{} at 3{,}612). Token accuracy and exact match of our rows come from a second decoding pass of the same checkpoints with the same settings (for TinyStories-Instruct on a different GPU); bf16 arithmetic flips a few near-tied tokens, so its task scores differ from those of the first pass by at most \reconPassMaxDiff{} points. The task scores printed here are those of the first pass, as in \cref{tab:compression} and the main text.}
  \label{tab:exact}
  \centering\footnotesize\renewcommand{\arraystretch}{0.92}
  \input{tables/tab_recon_exact}
\end{table}

\begin{table}[!htbp]
  \caption{\textbf{ROUGE of the reconstruction} from the encoded codes, TinyStories-Instruct, at every size of our latent and every NCM level (same 384 dev stories; every decoded text is saved with the readings). At 3.0\,kbit our latent reaches ROUGE-L \tsiRecRougeOurs{}; NCM needs about \tsiRecRougeNcmRatio$\times$ the bits for the same ROUGE-L.}
  \label{tab:recon-rouge}
  \centering\small
  \resizebox{\textwidth}{!}{\input{tables/tab_recon_rouge}}
\end{table}

\subsection{Step regions and position chunks at every code depth}
\label{app:controls-depth}
\begin{figure}[!htbp]
  \centering
  \includegraphics[width=\textwidth]{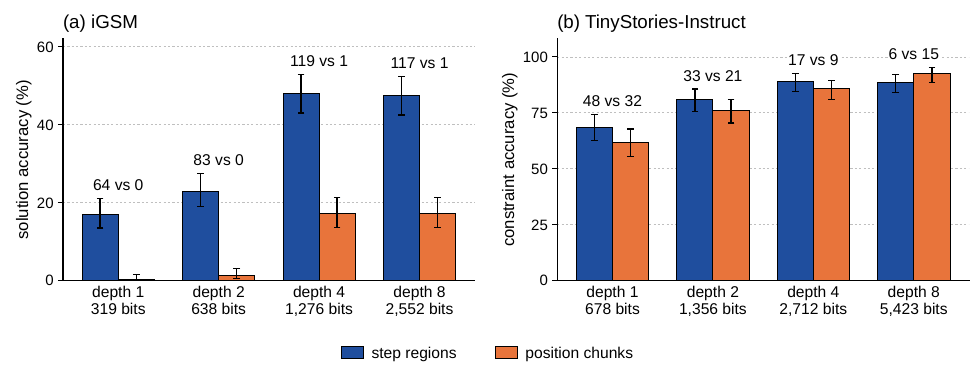}
  \caption{\textbf{Step regions beat position chunks on derivations at every code depth; on stories neither layout is ahead across depths.} Task score from encoded codes (codes only, no gist code) of the final checkpoints of the step-region and position-chunk models, at depth $k$ = 1, 2, 4, 8; both layouts spend the same bits at each depth (16 regions on iGSM, 34 on TinyStories-Instruct). Bars: 95\% Wilson intervals. Above each pair: problems (stories) solved only with step regions vs only with position chunks, on the same 384 iGSM problems and 239 word-prompted stories.}
  \label{fig:controls-depth}
\end{figure}

\Cref{sec:steps} compares the two layouts at depth 4. Both final checkpoints were also read at depths 1, 2 and 8 (\cref{fig:controls-depth}); the comparison across depths was not specified in advance. On iGSM step regions solve more problems at every depth, and the gap is already present at depth 1, where each step or chunk has a single code of two symbols. On TinyStories-Instruct the differences are small and change sign between depths: step regions are ahead at depth 1 and position chunks at depth 8.

\subsection{Text quality from the prompt}
\label{app:text}
\Cref{tab:text} gives ROUGE-L, generative perplexity and unigram entropy of every system on the two text tasks.
\begin{table}[!htbp]
  \caption{ROUGE-L against the reference, generative perplexity (GPT-2 large) and unigram entropy of every TinyStories-Instruct and XSum system (from the prompt unless marked ``encoded codes''; two values: seeds 0 and 1).}
  \label{tab:text}
  \centering\small
  \input{tables/tab_text_metrics}
\end{table}

\subsection{MDLM's sampler on the masked diffusion checkpoint}
\label{app:mdlm}
\Cref{tab:mdlm} decodes the masked diffusion checkpoint with MDLM's ancestral sampler at three step counts.
\begin{table}[!htbp]
  \caption{Task score (0--100) of the masked diffusion model of \cref{tab:prompt} decoded with MDLM's ancestral sampler (seed 0; 384 dev rows).}
  \label{tab:mdlm}
  \centering\small
  \begin{tabular}{@{}lrrrrrr@{}}
    \toprule
    & \multicolumn{2}{c}{15 steps} & \multicolumn{2}{c}{30 steps} & \multicolumn{2}{c}{60 steps} \\
    task & sampled & greedy & sampled & greedy & sampled & greedy \\
    \midrule
    iGSM (solution accuracy) & 34.1 & 37.0 & 37.2 & 44.5 & 44.0 & 45.8 \\
    TinyStories-Instruct (constraint accuracy) & 63.6 & 78.2 & 66.1 & 74.5 & 70.3 & 77.4 \\
    \bottomrule
  \end{tabular}
\end{table}

\subsection{Information budget}
\label{app:budget}
Given $B$ bits about the true iGSM answer, counted under each system's own model, the masked diffusion model's own code reaches a solution accuracy of 71.9\% at 5.2 bits, 86.7\% at 18 and 99.2\% at 36 (its whole answer costs \igsmInfoBitsLlada{} bits on average, GPT's \igsmInfoBitsGpt{}), against 45.8\% for our encoded gist code (82 bits under the gist planner) and 73.2\% for the encoded plan (163 bits). Our latents are a deterministic function of the answer, so these bits are the cost of modelling the codes, not information lost. For the same reason the token models' code lengths bound what the codes can leave open given the prompt ($H(c\mid\x)\le H(\y\mid\x)\le$ \igsmInfoBitsLlada{} bits), and the planners' excess over them, at least \igsmModelErrMinLlada{} bits, is modelling error (\cref{eq:ratesplit}). How much of $\Splan$ the gist planner recovers from the prompt, from its dev cross-entropy with and without the prompt: iGSM 81.1 of 162.0 bits remain (it recovers 50\%), TinyStories-Instruct 232.4 of 260.4 (11\%), XSum 253.9 of 257.2 (1\%). These shares describe the planner; how much the prompt determines is bounded in \cref{sec:prompt} ($H(c\mid\x)\le H(\y\mid\x)$).

\section{Generation from the prompt: every system}
\label{app:prompt-table}
\Cref{tab:prompt} gives every system generating from the prompt alone, for both seeds, with sequential calls and total FLOPs per answer; \cref{fig:prompt} and \cref{fig:snapshot-full} plot the same readings.
\begin{table*}[!htbp]
  \caption{\textbf{Generating from the prompt alone}, every system: task score (0--100) for two seeds (s0 / s1), sequential calls per answer and TF, total FLOPs per answer in TFLOPs (both seed 0; FLOPs from PyTorch's counter on 32 dev answers; $^\ast$GPT and AR decoded with a KV cache, their scores from the same models decoded without one, which give identical answers in fp32); 384 dev rows (TinyStories-Instruct: the 239 that require words). We do not measure latency. \ours: gist planner, trace planner, decoder; ``gist code only'': gist planner and decoder. MDLM's sampler on the masked diffusion checkpoint is in \cref{tab:mdlm}. A dash: not run.}
  \label{tab:prompt}
  \centering\small
  \resizebox{\textwidth}{!}{\input{tables/tab_prompt_only}}
\end{table*}

\paragraph{What did not close the gap.}\label{app:closing}
Two changes on iGSM, each aimed at one explanation, left the score where it was or lowered it. \emph{More planner compute per decision}: trace planners trained with 8 and 16 passes per call instead of 4 solve \igsmPassesPoEight{} and \igsmPassesPoSixteen{} of problems against \igsmPassesPoFour{} (paired, \igsmPassesOnlyEight{} against \igsmPassesBaseOnlyEight{} and \igsmPassesOnlySixteen{} against \igsmPassesBaseOnlySixteen{} problems solved by only one of the two). \emph{A decoder used to planned codes}: fine-tuning the decoder on a mix of encoded and planned codes lowered the score from the prompt from \igsmTunedPoStart{} to \igsmTunedPoEnd{}, and from encoded codes from \igsmTunedTrueStart{} to \igsmTunedTrueEnd{}, within \igsmTunedU{} updates, where we ended the run: planned codes often describe a different answer than the reference, and the decoder learned to trust its codes less. These readings point to planners that compute the values step by step; we have not built one.

\section{Interchange tests}
\label{app:edit}
\begin{table}[!htbp]
  \caption{\textbf{Edit success and specificity.} A step follows when it writes the new value (iGSM) or comes out closer to the donor's sentence than to its own (text). Other steps are unchanged when they decode to the same tokens; the last column swaps the gist code instead. Percent; two values: seeds 0 and 1.}
  \label{tab:causal}
  \centering\small
  \input{tables/tab_causal}
\end{table}
\Cref{fig:edit-examples} shows two edits. \paragraph{Protocol.} iGSM: for each of 306 dev answers with at least two steps, one step's value is changed in the reference answer, only that step's code is re-encoded, and the answer is decoded with every other latent unchanged; ``follows'' = the step writes the new value; dependent steps are scored for keeping the old value. The repair test takes prompt-only answers, replaces the predicted code of one step (wrong or right) with its encoded code, and re-decodes. Text: for 378 (TinyStories-Instruct) and 373 (XSum) pairs of dev answers, one row's code is replaced by the code of a row of the other answer.
\begin{figure}[!htbp]
  \centering
  \fbox{\begin{minipage}[c]{0.9\textwidth}\small
    \textbf{iGSM, step 2 of 3: its value edited 17 $\to$ 4} (only that step's code re-encoded)\\[2pt]
    \textit{before:} \ldots{} so B = 21 * k = 21 * 3 = \textbf{17}. Define \ldots{} Creatures as F; so F = B + k = 17 + 3 = 20.\\
    \textit{after:}\phantom{e} \ldots{} so B = 21 * k = 21 * 3 = \textcolor{ours}{\textbf{4}}. Define \ldots{} Creatures as F; so F = B + k = 17 + 3 = 20.\\[6pt]
    \textbf{TinyStories-Instruct, sentence 12: its code replaced by another story's}\\[2pt]
    \textit{before:} Lily smiled and said, ``I love playing with my friends.''\\
    \textit{donor:}\phantom{e} As they walked to the police station, they met a man who was deaf.\\
    \textit{after:}\phantom{ee} \textcolor{ours}{As they walked to the picnic road, Lily met a boy who was delicious.}\\[2pt]
    \textit{(the gist code, the prompt and every other step's code are unchanged)}
  \end{minipage}}
  \caption{Two edits from the encoded codes (chosen for length).}
  \label{fig:edit-examples}
\end{figure}

\section{Shared trace codes restore the coordination of names}
\label{sec:window}

\begin{figure}[!htbp]
  \halfwidthfig{\includegraphics[width=3.25in]{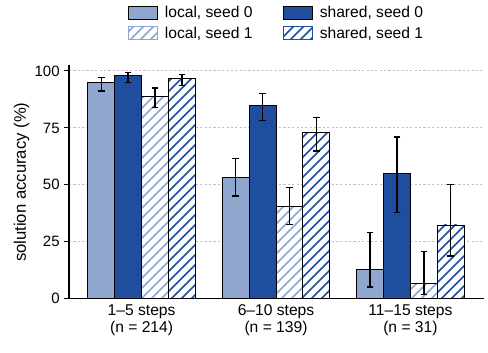}}{%
  \caption{\textbf{Reading every trace code removes the naming errors of parallel steps.} iGSM solution accuracy from the encoded codes (depth 4) by answer length, when each step reads only its own trace code (local) or every step's (shared): same codes, same bits; 95\% Wilson intervals.}
  \label{fig:window}}
\end{figure}

Steps of one answer share names: a name chosen in one step must be reused in the next. A step written in parallel from its own trace code alone cannot see the names other steps choose. On iGSM, where steps share variable names, most of the local decoder's failures were exactly this: 82\% of its wrong tokens were variable letters, and 77 of 106 failed answers used a letter that no step defined. We found this by reading failures after the fact, then tested the fix: let every step read every trace code (\cref{fig:window}). The same codes then reconstruct \igsmWindow{} instead of \igsmOursKfour{} (seed 1: \igsmWindowSone{} instead of \igsmOursKfourSone{}; 78 answers fixed against 8 broken, paired), with the largest gains on long answers (6--10 steps \winLenMidA{} $\to$ \winLenMidW{}; 11--15 steps \winLenLongA{} $\to$ \winLenLongW{}). On TinyStories-Instruct and XSum, whose steps share fewer names, the two are level (\tsiWindow{} vs.\ \tsiOurs{}; \xsumWindow{} vs.\ \xsumOurs{}).

\section{Prompt-blind reconstructions on TinyStories-Instruct}
\label{app:blind-samples}
The prompt-blind model keeps a story's plot and most of its sentences but replaces specific words, which are the words constraint accuracy counts. Dev story 6821, decoded from its encoded codes at code depth 8, first four sentences:

\noindent\textit{Reference:} Once upon a time there were two friends, a boy and a girl, who loved playing together. One day they were playing hide and seek. The girl found a great spot to hide, but then realised that she had left something very important behind. She ran to the boy and said, ``Please can you lend me your body?'' The boy said, ``Yes, I will lend you my body.''

\noindent\textit{Prompt-blind decode:} Once upon a time there were two friends: a boy and a girl, who loved playing together. One day they were playing hide and seek. The girl found a fun spot to hide, so she realised that she had left something very valuable inside. She ran to the boy and said, ``Can you help me borrow your waist?'' The boy said, ``Yes, I will lend you my collar.''

\section{Depth at a fixed answer length}
\label{app:depth}
\begin{table}[!htbp]
  \caption{Change in the log-odds of solution accuracy and in sequential calls per level of dependency depth with the number of steps held fixed (iGSM, per-length fixed effects, 293 problems with 3--12 steps, problem bootstrap 95\% intervals).}
  \label{tab:depth}
  \centering\small
  \input{tables/tab_depth}
\end{table}
\begin{figure}[!htbp]
  \centering
  \includegraphics[width=\textwidth]{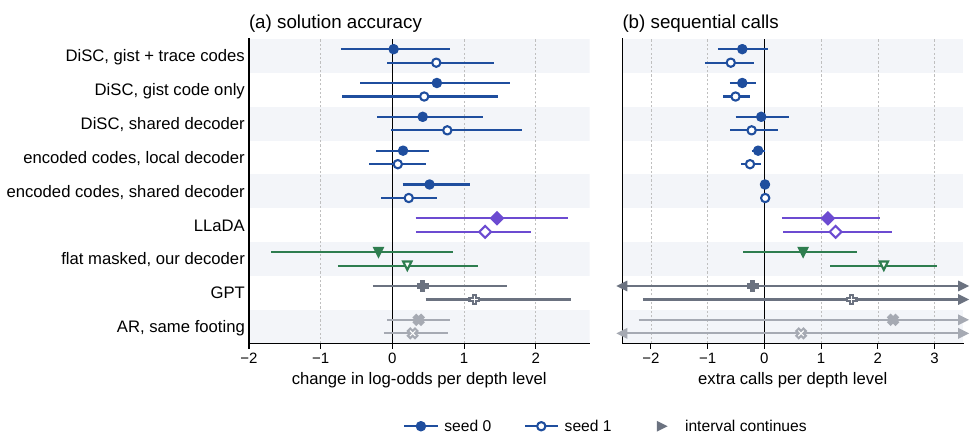}
  \caption{\textbf{At a fixed answer length, deeper problems cost no system quality, and only the masked diffusion and flat models spend more calls on them.} iGSM, every system at its final checkpoint: change in the log-odds of solution accuracy (left) and in sequential calls (right) per level of dependency depth, with per-length fixed effects (293 problems with 3--12 steps); bootstrap 95\% intervals; filled seed 0, hollow seed 1.}
  \label{fig:depth}
\end{figure}
\Cref{tab:depth} and \cref{fig:depth} give the effect of depth at a fixed answer length. On iGSM, depth and answer length move together (Pearson 0.95). Holding the number of steps fixed (per-length fixed effects; within a length, answer tokens do not vary with depth, $r{=}0.04$, while the widest level does, $r{=}{-}0.86$), no system did worse on deeper problems; where an interval excludes zero (LLaDA on both seeds, GPT on seed 1), deeper and narrower problems were solved more often. Our calls did not grow with depth (\depthOursCallsSzero{} and \depthOursCallsSone{} calls per level), while LLaDA's confidence decoding spent \depthLladaCallsSzero{} and \depthLladaCallsSone{} more calls per level. This analysis was done after the main runs.

\section{Reproducibility and practical notes}
\label{app:repro}

\paragraph{Data and hardware.} iGSM is the public set of 1M problems extended to 2.9M with the official generator and fixed seeds; TinyStories-Instruct and XSum are the public releases, split as in \cref{tab:tasks}. Every run, with its parameters, updates and seed, is listed in the repository. The runs used one NVIDIA GB10, one RTX 5090 and rented RTX 4090, RTX 3090 and H100 GPUs.

\paragraph{Practical notes.} FSQ inputs saturated (most dimensions stuck at the extreme level) until we added the range penalty; trace codes collapsed to copies of each other until we added the decorrelation term and a separate projection per slot. Changing only the trace planner (masking schedules, a per-pass loss, a joint prefix model) did not change prompt-only accuracy on a frozen stage 1, which pointed us to the gist planner as the component to study. Decoding on GPUs is not bit-deterministic: re-decoding the same latent can change one answer in a few hundred.

\section{How we arrived at this architecture}
\label{app:history}
Each component of the method was chosen after a measurement, and we list them in the order we made them. Readings on our internal development tasks (toy copy-and-bind and free-choice sets, used only during design) are marked.

\paragraph{From a dense code to a gist code of nested slots.} Our first latent was a dense code learned end to end with its decoder. Three readings retired it: swapping the code between examples did not change the output (the decoder ignored it); the decoder recovered almost every token from its own partial input; and a two-code lookup table matched the full stack (64.4\% against 64.3\%), so the code behaved as a cipher of the answer rather than a summary of it. Training the gist code end to end with a decoder collapsed it to a single distinct code in its first slot, and normalisation, KL weighting, a continuous code and a variance floor alone did not prevent this. Staged training did: the gist code first regresses pooled features of a frozen copy of the encoder, with an InfoNCE term that has no average answer to fall back on, and only later becomes the bottleneck of a decoder. Pooling with the first four cosine coefficients kept more of the gist code alive than mean pooling (171 against 129 live bits), and a range guard on FSQ's inputs raised the share of answers identified from their gist code from 45.6\% to 93.2\% (before it, 80\% of values sat at an extreme level). Splitting the gist code into 16 nested slots replaced the dense code.

\paragraph{From one gist code to one code per step.} A gist code alone did not pay for itself in bits against a flat model, and per-step refinements computed from the gist code added almost nothing (0.0003 nats per token). Codes trained jointly with a fresh decoder carried 48--110 bits per answer. This moved the method to trace codes learned through the decoder, with a planner that predicts them.

\paragraph{Where rows begin and end.} With the gist code only, step-aligned rows did not beat fixed chunks on the last rows of iGSM answers. With trace codes the picture reversed: aligned rows were reconstructed as well with 4 code slots as with 8, while fixed chunks needed slots 5--8 and still did worse, because 80\% of their number tokens sat in a chunk that did not contain the start of their step (6\% for aligned rows). We adopted step-aligned rows on every task. The step-region and position-chunk controls of \cref{sec:steps} repeat this comparison at the final scale.

\paragraph{What each trace code reads.} An encoder on the full-attention states of the frozen encoder leaked other rows' content and had a higher name loss (0.468 against 0.354). A local encoder with trainable cross-attention to the prompt and to the whole answer, each starting at zero, beat the purely local encoder on the free-choice development task by 7.7 points of fully correct answers at 24k updates ([5.5, 10.0]) and 4.4 points at 40k ([2.1, 6.7]), and it invented fewer names (41.4\% against 55.2\%). It is the trace-code encoder of our main (local) model.

\paragraph{Slots, projections and guards.} Two slots sharing one projection produced near-identical codes (99.8\% duplicates), and orthogonal query initialisation did not fix it; a separate projection per slot did. Under a variance floor alone, a row's code values collapsed onto a single direction; a small decorrelation term (weight 0.04; at 1.0 it shrank the spread) fixed it. Block-causal attention over nested slot levels keeps coarse slots independent of finer ones, so a reader can stop at any prefix.

\paragraph{Reading the prompt.} With only the frozen 2-layer prompt encoder, models wrote names they had memorised rather than the prompt's (94.0\% on training names, 0.0\% on unseen names). A trainable reader over the prompt encoder's states, identity at initialisation, lowered the trace planner's bits from 213.9 to 184.6 at matched updates; 4 layers matched 6 (184.5), so every prompt-reading module has a 4-layer reader. No copy head or pointer is used. A related reading shaped the task choice: when the prompt fixes every answer token, the latent carries nothing (its gain fell from 95 bits to 0 as the no-latent loss fell to 0.02 nats), so a latent holds only what the prompt leaves open.

\paragraph{Writing all steps at once.} Writing step by step gave the same answers as writing all steps at once (73.2\% both) at 44.1 against 7.9 calls, so the decoder's self-attention stays inside each step. At the resulting ceiling, 82\% of wrong tokens were variable letters and 77 of 106 failed answers used a letter no step defined, while steps with derived operands were right 96.4\% of the time: the missing ingredient was agreement between steps on free choices. Letting every step read every step's codes (the shared decoder) restored it (\cref{sec:window}).

\paragraph{How many slots the planner writes.} In an earlier version of the model on iGSM, reconstruction from trace codes alone rose from 8.1\% at one slot to 49.2\% at four and stayed level at eight, so the trace planner writes four slots per step on every task. Their roles on iGSM are readable: slot 1 the quantity's name, slot 2 its numbers, slot 4 the variable letter.

\paragraph{The planners.} Grouping the gist code's 32 symbols into 6 calls stayed within 4.3--12.5\% of a fully autoregressive gist planner's bits while cutting its calls two- to threefold. For the trace codes, parallel commit rounds beat a planner that writes one step per call (39.1\% at 28 calls against 24.2\% at 30) and gave the encoded trace codes a lower rate than a one-shot planner did (160 against 222 bits). We also tried to improve generation from the prompt by changing only the trace planner (hiding all codes in half of the training rows; a loss after each pass; a joint prefix model), by charging the stage-1 codes a rate under a jointly trained planner, and by reinforcement learning on the planners. None of these moved prompt-only accuracy beyond the supervised gist planner trained longer, and the rate term emptied the slots that hold the values. Together with the repair test of \cref{sec:prompt}, these readings point to the planners as what sets quality from the prompt.

\paragraph{Tasks.} Toy tasks served for design and are not reported; GSM8K was dropped because every system sat at the floor on final answers at our scale; unconditional TinyStories was replaced by TinyStories-Instruct so that generation has a prompt; a long-context path-finding task was dropped because the latent could not locate a short answer in inputs of 2--4k tokens; XSum was added because NCM reports it.

\end{document}

%% file: macros.tex
\definecolor{ours}{HTML}{257DE0}
\definecolor{oursdark}{HTML}{0F4A96}
\definecolor{ncm}{HTML}{F47230}
\definecolor{plainae}{HTML}{00B894}
\definecolor{llada}{HTML}{6A4CE2}
\definecolor{flat}{HTML}{008A17}

\newcommand{\x}{\mathbf{x}}          %
\newcommand{\y}{\mathbf{y}}          %
\newcommand{\Splan}{\mathbf{g}}      %
\newcommand{\C}{\mathbf{z}}          %
\newcommand{\Reg}{B}                 %
\newcommand{\kslots}{k}              %
\newcommand{\ours}{\textsc{DiSC}}     %

\newif\ifarxivversion
\arxivversionfalse

%% file: numbers.tex
\newcommand{\igsmOursKfour}{73.2\%}
\newcommand{\igsmOursKfourSone}{64.6\%}
\newcommand{\igsmWindow}{89.6\%}
\newcommand{\igsmWindowSone}{82.8\%}

\newcommand{\igsmZero}{3.1\%}
\newcommand{\tsiOurs}{87.4\%}
\newcommand{\tsiWindow}{89.1\%}

\newcommand{\tsiZero}{13.0\%}
\newcommand{\xsumOurs}{77.2}

\newcommand{\xsumWindow}{78.3}
\newcommand{\xsumZero}{20.1}

\newcommand{\igsmPoOurs}{39.1\%}

\newcommand{\igsmPoLlada}{39.1\%}
\newcommand{\igsmPoLladaSone}{32.8\%}
\newcommand{\igsmPoGpt}{97.1\%}
\newcommand{\igsmPoNcm}{4.2\%}
\newcommand{\igsmPoNcmSone}{21.1\%}
\newcommand{\tsiPoOurs}{53.6\%}
\newcommand{\tsiPoOursSone}{52.3\%}
\newcommand{\tsiPoLlada}{46.9\%}

\newcommand{\tsiPoNcm}{53.6\%}

\newcommand{\xsumPoOurs}{10.7}
\newcommand{\xsumPoOursSone}{11.1}
\newcommand{\xsumPoLlada}{20.6}

\newcommand{\xsumPoGpt}{23.1}

\newcommand{\igsmEditFollow}{90.5\%}
\newcommand{\tsiSwapFollow}{94.4\%}

\newcommand{\depthOursCallsSzero}{-0.39}
\newcommand{\depthOursCallsSone}{-0.59}
\newcommand{\depthLladaCallsSzero}{+1.12}
\newcommand{\depthLladaCallsSone}{+1.25}
\newcommand{\winLenMidA}{53.2\%}
\newcommand{\winLenMidW}{84.9\%}
\newcommand{\winLenLongA}{12.9\%}
\newcommand{\winLenLongW}{54.8\%}

\newcommand{\xsumSwapFollow}{13.9\%}

\newcommand{\xsumSSwapKept}{6.6\%}

\newcommand{\igsmPoFlat}{11.7\%}

\newcommand{\igsmCallsOurs}{28}

\newcommand{\igsmCallsLlada}{15}

\newcommand{\igsmCallsGpt}{112}

\newcommand{\igsmCallsNcm}{12}

\newcommand{\tsiPoAr}{84.9\%}

\newcommand{\tsiCallsOurs}{53}

\newcommand{\xsumPoLeadOne}{12.2}
\newcommand{\igsmMdlmFifteen}{37.0\%}
\newcommand{\igsmMdlmSixty}{45.8\%}
\newcommand{\tsiMdlmFifteen}{78.2\%}

\newcommand{\igsmRepair}{82.3\%}
\newcommand{\igsmRepairK}{98}
\newcommand{\igsmRepairN}{119}
\newcommand{\igsmBreakK}{0}
\newcommand{\igsmBreakN}{187}

\newcommand{\igsmEditN}{306}

\newcommand{\xsumSwapFollowSone}{21.7\%}

\newcommand{\igsmNcmFull}{99.2\%}
\newcommand{\tsiNcmFull}{96.7\%}
\newcommand{\xsumNcmFull}{98.4}

\newcommand{\igsmTokOurs}{98.2\%}
\newcommand{\igsmTokNcm}{49.8\%}
\newcommand{\tsiTokOurs}{85.3\%}
\newcommand{\tsiTokNcm}{50.4\%}
\newcommand{\tsiRecRougeOurs}{87.4}

\newcommand{\tsiRecRougeNcmRatio}{3.0}

\newcommand{\igsmGBitsCond}{81}
\newcommand{\igsmGBitsUncond}{162}
\newcommand{\igsmGResolvedPct}{50}
\newcommand{\tsiGBitsCond}{232}
\newcommand{\tsiGBitsUncond}{260}
\newcommand{\tsiGResolvedPct}{11}
\newcommand{\xsumGBitsCond}{254}
\newcommand{\xsumGBitsUncond}{257}
\newcommand{\xsumGResolvedPct}{1}

\newcommand{\tsiBlindRougeNcmRatio}{2.1}

\newcommand{\igsmDtwobEnd}{47.9\%}

\newcommand{\igsmDtwoEnd}{17.2\%}

\newcommand{\igsmDtwobEndLo}{43.0\%}
\newcommand{\igsmDtwobEndHi}{52.9\%}
\newcommand{\igsmEndDtwobOnly}{119}
\newcommand{\igsmEndDtwoOnly}{1}
\newcommand{\igsmEndPairP}{\ensuremath{1.8\times10^{-34}}}
\newcommand{\igsmEndPairN}{384}
\newcommand{\tsiDtwobEnd}{89.1\%}

\newcommand{\tsiDtwoEnd}{85.8\%}

\newcommand{\tsiEndPairP}{0.169}

\newcommand{\xsumGridSame}{11{,}234}
\newcommand{\xsumDevN}{11{,}238}

\newcommand{\xsumEoneNcmSpanIn}{73.5\%}
\newcommand{\xsumEoneNcmSpanOver}{95.4\%}

\newcommand{\tsiEoneOursFollow}{94.4\%}
\newcommand{\tsiEoneNcmIntactIn}{83.0\%}
\newcommand{\tsiEoneNcmIntactOver}{10.2\%}
\newcommand{\tsiEoneNcmFollowIn}{38.4\%}
\newcommand{\tsiEoneNcmFollowOver}{68.5\%}
\newcommand{\tsiEoneNcmSpanIn}{64.8\%}
\newcommand{\tsiEoneNcmSpanOver}{95.8\%}
\newcommand{\tsiEoneNcmEmptyIn}{43}
\newcommand{\tsiEoneNcmFullIntactIn}{99.7\%}
\newcommand{\tsiEoneNcmFullSpanIn}{91.3\%}
\newcommand{\tsiEoneNcmFullRatio}{6.3}
\newcommand{\igsmCtlOverlap}{26.0\%}

\newcommand{\igsmCtlTold}{18.0\%}

\newcommand{\igsmCtlShuffled}{41.9\%}

\newcommand{\igsmCtlShuffledP}{0.003}

\newcommand{\igsmCtlOverlapPeak}{51.6\%}
\newcommand{\igsmCtlOverlapPeakRef}{33.6\%}
\newcommand{\igsmCtlOverlapPeakU}{39{,}000}

\newcommand{\igsmCtlToldKtwo}{14.1\%}

\newcommand{\igsmCtlShuffledMalformed}{10.2\%}

\newcommand{\igsmCtlChunksMalformed}{18.9\%}

\newcommand{\igsmCtlStepsKone}{16.9\%}
\newcommand{\igsmCtlStepsKtwo}{22.9\%}

\newcommand{\igsmCtlStepsMalformedMax}{0.4\%}

\newcommand{\igsmXdepOurs}{11.8\%}

\newcommand{\igsmXdepGpt}{97.9\%}

\newcommand{\igsmXdepAr}{94.3\%}

\newcommand{\igsmXdepLlada}{28.3\%}

\newcommand{\igsmXdepFlat}{21.3\%}

\newcommand{\igsmXdepN}{473}
\newcommand{\igsmXdepTargets}{306}
\newcommand{\igsmXdepNoise}{1.1\%}

\newcommand{\igsmBitsPlanners}{163}
\newcommand{\igsmModelErrMin}{124}
\newcommand{\tsiBitsGpt}{248.8}

\newcommand{\tsiBitsPlanners}{1{,}144}
\newcommand{\tsiModelErrMin}{895}
\newcommand{\xsumBitsGpt}{120.8}

\newcommand{\xsumBitsPlanners}{337}
\newcommand{\xsumModelErrMin}{216}
\newcommand{\igsmInfoBitsLlada}{45.2}
\newcommand{\igsmInfoBitsGpt}{38.8}
\newcommand{\igsmModelErrMinLlada}{118}
\newcommand{\igsmTfOurs}{1.58}
\newcommand{\igsmTfLlada}{2.49}
\newcommand{\igsmTfGpt}{0.067}

\newcommand{\igsmPlOursBits}{854}
\newcommand{\igsmPlVaeKlBits}{1{,}313}
\newcommand{\igsmPlVaeKlRatio}{1.54}
\newcommand{\igsmPlVaeKlScore}{79.9}
\newcommand{\igsmPlOursScore}{73.2}

\newcommand{\igsmPlNcmRatio}{12.7}

\newcommand{\igsmPlColaRatio}{4.9}

\newcommand{\igsmPlColaAloneRatio}{5.5}

\newcommand{\igsmPlTextBits}{736}

\newcommand{\igsmPlStepVaeBetaSmallBits}{494}
\newcommand{\igsmPlStepVaeBetaSmallRatio}{0.58}

\newcommand{\igsmPlVaeParamsM}{47.2}
\newcommand{\igsmPlStepVaeParamsM}{47.7}
\newcommand{\igsmPlBoundBits}{29}
\newcommand{\igsmPlBoundPct}{3.4}

\newcommand{\igsmBlindPlScore}{64.3}
\newcommand{\igsmBlindPlBits}{908}
\newcommand{\igsmBlindPlNcmRatio}{11.6}
\newcommand{\tsiPlOursBits}{2{,}011}
\newcommand{\tsiPlVaeKlBits}{2{,}270}
\newcommand{\tsiPlVaeKlRatio}{1.13}
\newcommand{\tsiPlVaeKlScore}{95.4}
\newcommand{\tsiPlOursScore}{87.4}

\newcommand{\tsiPlNcmRatio}{4.2}

\newcommand{\tsiPlColaRatio}{2.7}

\newcommand{\tsiPlColaAloneRatio}{2.7}

\newcommand{\tsiPlTextBits}{1{,}542}

\newcommand{\tsiPlVaeBetaSmallRatio}{1.48}

\newcommand{\tsiPlStepVaeBetaSmallRatio}{1.15}

\newcommand{\tsiPlVaeParamsM}{52.0}

\newcommand{\tsiPlBoundBits}{76}
\newcommand{\tsiPlBoundPct}{3.8}

\newcommand{\tsiBlindPlScore}{21.3}
\newcommand{\tsiBlindPlBits}{2{,}007}
\newcommand{\tsiBlindPlNcmRatio}{0.83}
\newcommand{\xsumPlOursBits}{578}
\newcommand{\xsumPlVaeKlBits}{451}
\newcommand{\xsumPlVaeKlRatio}{0.78}
\newcommand{\xsumPlVaeKlScore}{97.9}
\newcommand{\xsumPlOursScore}{77.2}

\newcommand{\xsumPlNcmRatio}{1.89}

\newcommand{\xsumPlColaRatio}{1.00}

\newcommand{\xsumPlColaAloneRatio}{1.03}

\newcommand{\xsumPlSonarRatio}{2.1}
\newcommand{\xsumPlTextBits}{307}

\newcommand{\xsumPlVaeBetaSmallRatio}{0.62}

\newcommand{\xsumPlStepVaeParamsM}{52.4}
\newcommand{\xsumPlBoundBits}{6}
\newcommand{\xsumPlBoundPct}{1.0}

\newcommand{\xsumBlindPlNcmRatio}{1.65}
\newcommand{\igsmPassesPoEight}{40.9\%}
\newcommand{\igsmPassesOnlyEight}{17}
\newcommand{\igsmPassesBaseOnlyEight}{10}
\newcommand{\igsmPassesPoSixteen}{40.6\%}
\newcommand{\igsmPassesOnlySixteen}{14}
\newcommand{\igsmPassesBaseOnlySixteen}{8}
\newcommand{\igsmPassesPoFour}{39.1\%}

\newcommand{\igsmTunedPoStart}{39.1\%}
\newcommand{\igsmTunedPoEnd}{26.6\%}
\newcommand{\igsmTunedTrueStart}{72.9\%}
\newcommand{\igsmTunedTrueEnd}{32.0\%}
\newcommand{\igsmTunedU}{6{,}000}
\newcommand{\igsmStepsBits}{538}
\newcommand{\igsmChunksBits}{557}

\newcommand{\tsiStepsBits}{1{,}651}
\newcommand{\tsiChunksBits}{1{,}780}

\newcommand{\reconPassMaxDiff}{1.7}

%% file: tables/tab_plans.tex
\begin{tabular}{@{}lrrr@{}}
\toprule
latent & iGSM & TS-Instr. & XSum \\
\midrule
\ours{}: gist + 4 trace slots (score) & 73.2\% & 87.4\% & 77.2 \\
\ours{}: its bits & 854 & 2{,}011 & 578 \\
\midrule
NCM, codes cut to fewer levels & 10{,}868 (12.7$\times$) & 8{,}437 (4.2$\times$) & 1{,}092 (1.89$\times$) \\
Cola-DLM text VAE (per token) & 4{,}214 (4.9$\times$) & 5{,}444 (2.7$\times$) & 579 (1.00$\times$) \\
\quad the same, without the prompt & 4{,}671 (5.5$\times$) & 5{,}459 (2.7$\times$) & 596 (1.03$\times$) \\
SONAR, the LCM space (per sentence) & never (best 2.1\%) & never (best 80.8\%) & $\le$\,1{,}205 (2.1$\times$) \\
answer tokens, frequency code (lossless) & 736 (0.86$\times$) & 1{,}542 (0.77$\times$) & 307 (0.53$\times$) \\
\midrule
\multicolumn{4}{@{}l}{\textit{trained here for rate: per-token VAE on our data, at our size}} \\
\quad KL weight $\beta = 0.1$ & 1{,}598 (1.87$\times$) & 2{,}974 (1.48$\times$) & 359 (0.62$\times$) \\
\quad KL weight $\beta = 1$ & never (best 10.9\%) & 2{,}922 (1.45$\times$) & 391 (0.68$\times$) \\
\multicolumn{4}{@{}l}{\textit{trained here for rate: the same recipe with one latent per step}} \\
\quad KL weight $\beta = 0.1$ & 494 (0.58$\times$) & 2{,}307 (1.15$\times$) & 440 (0.76$\times$) \\
\quad KL weight $\beta = 1$ & 965 (1.13$\times$) & \emph{not run} & 407 (0.70$\times$) \\
\bottomrule
\end{tabular}

%% file: tables/tab_controls.tex
\begin{tabular}{@{}lrrrrrrr@{}}
\toprule
 & steps split & \multicolumn{4}{c}{solution accuracy (\%) at code depth} & paired, depth 4 & malformed \\
\cmidrule(lr){3-6}
layout & across regions (\%) & 1 & 2 & 4 & 8 & only / only steps & sentences (\%) \\
\midrule
step regions & 5.2 & 16.9 & 22.9 & 47.9 & 47.4 & -- & 0.0 \\
random segments & 61.8 & 0.0 & 0.0 & 41.9 & 42.2 & 16 / 39 & 10.2 \\
overlapping chunks & 72.6 & 2.6 & 1.0 & 26.0 & 26.0 & 2 / 86 & 13.6 \\
told boundaries & 72.6 & 0.5 & 14.1 & 18.0 & 17.7 & 1 / 116 & 15.4 \\
position chunks & 72.6 & 0.3 & 1.3 & 17.2 & 17.2 & 1 / 119 & 18.9 \\
\bottomrule
\end{tabular}

%% file: tables/tab_depth_ratios.tex
\begin{tabular}{@{}lrrrrrrrrr@{}}
\toprule
 & \multicolumn{3}{c}{iGSM} & \multicolumn{3}{c}{TinyStories-Instruct} & \multicolumn{3}{c}{XSum} \\
\cmidrule(lr){2-4}\cmidrule(lr){5-7}\cmidrule(l){8-10}
code depth of ours & 2 & 4 & 8 & 2 & 4 & 8 & 2 & 4 & 8 \\
\midrule
NCM & 16.6 & 12.7 & 8.5 & 4.9 & 4.2 & 2.5 & 1.86 & 1.89 & 1.63 \\
Cola-DLM VAE, released & 6.5 & 4.9 & 3.3 & 4.3 & 2.7 & 1.52 & 1.19 & 1.00 & 0.75 \\
SONAR & -- & -- & -- & 23.8 & -- & -- & $\le$2.6 & $\le$2.1 & $\le$1.48 \\
VAE, per token, $\beta=0.1$ & 2.2 & 1.87 & 1.25 & 2.2 & 1.48 & 0.88 & 0.72 & 0.62 & 0.48 \\
VAE, per step, $\beta=0.1$ & 0.71 & 0.58 & 0.39 & 1.72 & 1.15 & 0.66 & 0.88 & 0.76 & 0.58 \\
answer tokens, lossless & 1.21 & 0.86 & 0.58 & 1.31 & 0.77 & 0.42 & 0.66 & 0.53 & 0.38 \\
\bottomrule
\end{tabular}

%% file: tables/tab_compression.tex
\begin{tabular}{@{}lrrr@{}}
\toprule
latent & bits & seed 0 & seed 1 \\
\midrule
\multicolumn{4}{@{}l}{\textit{iGSM} (task score: solution accuracy)} \\
\quad \ours{}: gist code only & 319 & 45.8 & 39.1 \\
\quad \ours{}: gist + trace codes, depth 4 & 1.59k & 73.2 & 64.6 \\
\quad \ours{} shared: gist + trace codes, depth 4 & 1.59k & 89.6 & 82.8 \\
\quad position chunks, no gist code (depth 4)$^\dagger$ & 1.28k & 17.2 & -- \\
\quad \ours{} without its gist code (depth 4)$^\dagger$ & 1.28k & -- & 49.2 \\
\quad NCM tokenizer, first 3 levels & 804 & 0.0 & -- \\
\quad NCM tokenizer, first 4 levels & 1.60k & 2.6 & -- \\
\quad NCM tokenizer, first 5 levels & 2.65k & 6.2 & -- \\
\quad NCM: bits to reach ours (depth 4) & 19.26k & 73.2 & -- \\
\quad our decoder without codes & 0 & 3.1 & -- \\
\midrule
\multicolumn{4}{@{}l}{\textit{TinyStories-Instruct} (task score: constraint accuracy)} \\
\quad \ours{}: gist code only & 319 & 33.1 & 34.7 \\
\quad \ours{}: gist + trace codes, depth 4 & 3.03k & 87.4 & 86.2 \\
\quad \ours{} shared: gist + trace codes, depth 4 & 3.03k & 89.1 & 90.8 \\
\quad position chunks, no gist code (depth 4)$^\dagger$ & 2.71k & 85.8 & -- \\
\quad NCM tokenizer, first 5 levels & 2.41k & 13.8 & -- \\
\quad NCM tokenizer, first 6 levels & 3.61k & 41.8 & -- \\
\quad NCM tokenizer, first 7 levels & 5.17k & 51.9 & -- \\
\quad NCM: bits to reach ours (depth 4) & 15.52k & 87.4 & -- \\
\quad our decoder without codes & 0 & 13.0 & -- \\
\midrule
\multicolumn{4}{@{}l}{\textit{XSum} (task score: ROUGE-L)} \\
\quad \ours{}: gist code only & 319 & 68.5 & 68.2 \\
\quad \ours{}: gist + trace codes, depth 4 & 638 & 77.2 & 78.1 \\
\quad \ours{} shared: gist + trace codes, depth 4 & 638 & 78.3 & 78.3 \\
\quad position chunks, no gist code (depth 4)$^\dagger$ & 319 & 58.5 & -- \\
\quad NCM tokenizer, first 4 levels & 528 & 46.5 & -- \\
\quad NCM tokenizer, first 5 levels & 852 & 57.2 & -- \\
\quad NCM tokenizer, first 6 levels & 1.27k & 67.2 & -- \\
\quad NCM: bits to reach ours (depth 4) & 2.01k & 77.2 & -- \\
\quad our decoder without codes & 0 & 20.1 & -- \\
\bottomrule
\end{tabular}

%% file: tables/tab_recon_exact.tex
\begin{tabular}{@{}lrrrr@{}}
\toprule
latent & bits & token accuracy & exact match & task score \\
\midrule
\multicolumn{5}{@{}l}{\textit{iGSM}} \\
\quad \ours{}: no code & 0 & 25.2 & 0.3 & 3.1 \\
\quad \ours{}: gist code only & 319 & 69.2 & 27.3 & 45.8 \\
\quad \ours{}: gist + trace codes, depth 1 & 638 & 87.2 & 31.2 & 47.7 \\
\quad \ours{}: gist + trace codes, depth 2 & 957 & 93.3 & 39.1 & 55.2 \\
\quad \ours{}: gist + trace codes, depth 4 & 1.59k & 98.2 & 59.4 & 73.2 \\
\quad \ours{}: gist + trace codes, depth 8 & 2.87k & 98.3 & 59.1 & 72.9 \\
\quad \ours{} without its gist code, depth 4 & 1.28k & 97.4 & 44.3 & 50.0 \\
\quad NCM: 1 level & 12 & 11.5 & 0.0 & 0.0 \\
\quad NCM: 2 levels & 276 & 27.4 & 0.0 & 0.0 \\
\quad NCM: 3 levels & 804 & 41.2 & 0.0 & 0.0 \\
\quad NCM: 4 levels & 1.60k & 49.8 & 0.3 & 2.6 \\
\quad NCM: 5 levels & 2.65k & 58.7 & 0.5 & 6.2 \\
\quad NCM: 6 levels & 3.97k & 65.9 & 3.6 & 8.6 \\
\quad NCM: 7 levels & 5.69k & 75.0 & 7.8 & 11.7 \\
\quad NCM: 8 levels & 7.80k & 87.6 & 14.8 & 17.7 \\
\quad NCM: 9 levels & 10.31k & 92.2 & 20.1 & 22.7 \\
\quad NCM: 10 levels & 13.34k & 95.8 & 25.3 & 27.6 \\
\quad NCM: 11 levels & 16.91k & 97.6 & 32.6 & 36.7 \\
\quad NCM: 12 levels & 21.13k & 100.0 & 98.4 & 99.2 \\
\midrule
\multicolumn{5}{@{}l}{\textit{TinyStories-Instruct}} \\
\quad \ours{}: no code & 0 & 6.2 & 0.0 & 13.0 \\
\quad \ours{}: gist code only & 319 & 10.3 & 0.0 & 33.1 \\
\quad \ours{}: gist + trace codes, depth 1 & 997 & 32.3 & 0.0 & 66.1 \\
\quad \ours{}: gist + trace codes, depth 2 & 1.68k & 57.3 & 0.0 & 78.7 \\
\quad \ours{}: gist + trace codes, depth 4 & 3.03k & 85.3 & 0.0 & 87.4 \\
\quad \ours{}: gist + trace codes, depth 8 & 5.74k & 92.4 & 2.1 & 90.8 \\
\quad \ours{} without its gist code, depth 4 & 2.71k & 84.7 & 0.3 & 87.0 \\
\quad NCM: 1 level & 12 & 4.9 & 0.0 & 0.0 \\
\quad NCM: 2 levels & 252 & 11.8 & 0.0 & 0.0 \\
\quad NCM: 3 levels & 732 & 18.8 & 0.0 & 0.0 \\
\quad NCM: 4 levels & 1.45k & 27.5 & 0.0 & 0.8 \\
\quad NCM: 5 levels & 2.41k & 40.7 & 0.0 & 13.8 \\
\quad NCM: 6 levels & 3.61k & 50.4 & 0.0 & 41.8 \\
\quad NCM: 7 levels & 5.17k & 62.9 & 0.0 & 51.9 \\
\quad NCM: 8 levels & 7.09k & 82.6 & 0.0 & 67.8 \\
\quad NCM: 9 levels & 9.37k & 88.1 & 0.0 & 75.7 \\
\quad NCM: 10 levels & 12.13k & 92.3 & 0.0 & 82.0 \\
\quad NCM: 11 levels & 15.37k & 95.1 & 0.8 & 87.0 \\
\quad NCM: 12 levels & 19.21k & 98.6 & 64.6 & 96.7 \\
\midrule
\multicolumn{5}{@{}l}{\textit{XSum}} \\
\quad \ours{}: no code & 0 & 3.7 & 0.0 & 20.1 \\
\quad \ours{}: gist code only & 319 & 67.2 & 1.6 & 68.5 \\
\quad \ours{}: gist + trace codes, depth 1 & 399 & 71.6 & 2.6 & 70.2 \\
\quad \ours{}: gist + trace codes, depth 2 & 478 & 73.4 & 2.6 & 71.8 \\
\quad \ours{}: gist + trace codes, depth 4 & 638 & 79.6 & 5.2 & 77.2 \\
\quad \ours{}: gist + trace codes, depth 8 & 957 & 84.3 & 8.6 & 82.1 \\
\quad \ours{} without its gist code, depth 4 & 319 & 54.0 & 0.0 & 52.5 \\
\quad NCM: 1 level & 48 & 9.0 & 0.0 & 17.2 \\
\quad NCM: 2 levels & 144 & 23.2 & 0.0 & 26.4 \\
\quad NCM: 3 levels & 300 & 35.0 & 0.0 & 36.2 \\
\quad NCM: 4 levels & 528 & 46.2 & 0.0 & 46.5 \\
\quad NCM: 5 levels & 852 & 58.0 & 0.0 & 57.2 \\
\quad NCM: 6 levels & 1.27k & 69.4 & 0.0 & 67.2 \\
\quad NCM: 7 levels & 1.79k & 78.7 & 0.0 & 74.3 \\
\quad NCM: 8 levels & 2.42k & 86.2 & 3.4 & 81.7 \\
\quad NCM: 9 levels & 3.19k & 99.0 & 76.0 & 98.4 \\
\bottomrule
\end{tabular}

%% file: tables/tab_recon_rouge.tex
\begin{tabular}{@{}lrrrrr@{}}
\toprule
latent & bits & ROUGE-1 & ROUGE-2 & ROUGE-L & token accuracy \\
\midrule
\ours{}: no code & 0 & 41.1 & 20.0 & 30.8 & 6.2 \\
\ours{}: gist code only & 319 & 55.9 & 29.4 & 41.1 & 10.3 \\
\ours{}: gist + trace codes, depth 1 & 997 & 73.3 & 49.7 & 62.9 & 32.3 \\
\ours{}: gist + trace codes, depth 2 & 1.68k & 81.3 & 64.0 & 76.4 & 57.3 \\
\ours{}: gist + trace codes, depth 4 & 3.03k & 89.2 & 78.7 & 87.4 & 85.3 \\
\ours{}: gist + trace codes, depth 8 & 5.74k & 94.1 & 88.2 & 93.5 & 92.4 \\
\ours{} without its gist code, depth 4 & 2.71k & 88.6 & 77.6 & 86.8 & 84.7 \\
NCM: 1 level & 12 & 15.7 & 5.7 & 13.5 & 4.9 \\
NCM: 2 levels & 252 & 40.3 & 11.6 & 27.2 & 11.8 \\
NCM: 3 levels & 732 & 50.6 & 16.6 & 35.4 & 18.8 \\
NCM: 4 levels & 1.45k & 60.5 & 21.9 & 44.9 & 27.5 \\
NCM: 5 levels & 2.41k & 69.2 & 31.1 & 55.8 & 40.7 \\
NCM: 6 levels & 3.61k & 74.5 & 39.4 & 63.5 & 50.4 \\
NCM: 7 levels & 5.17k & 79.2 & 50.0 & 71.4 & 62.9 \\
NCM: 8 levels & 7.09k & 86.7 & 69.2 & 83.3 & 82.6 \\
NCM: 9 levels & 9.37k & 90.1 & 77.7 & 88.1 & 88.1 \\
NCM: 10 levels & 12.13k & 93.1 & 85.0 & 92.1 & 92.3 \\
NCM: 11 levels & 15.37k & 95.4 & 90.3 & 94.9 & 95.1 \\
NCM: 12 levels & 19.21k & 98.7 & 98.2 & 98.7 & 98.6 \\
\bottomrule
\end{tabular}

%% file: tables/tab_text_metrics.tex
\begin{tabular}{@{}lrrrr@{}}
\toprule
 & ROUGE-L & perplexity & unigram entropy & words \\
\midrule
\multicolumn{5}{@{}l}{\textit{TinyStories-Instruct}} \\
\quad reference answers & 100 & 7.6 & 4.15 & 148 \\
\quad ours, encoded codes & 87.4 / 87.8 & 11.0 / 10.9 & 4.13 / 4.13 & 148 / 148 \\
\quad ours, shared decoder, encoded codes & 89.8 / 89.9 & 10.0 / 9.9 & 4.13 / 4.13 & 148 / 148 \\
\addlinespace[2pt]
\quad ours & 30.7 / 30.6 & 36.5 / 35.8 & 4.16 / 4.16 & 146 / 146 \\
\quad ours, gist code only & 33.5 / 33.5 & 20.3 / 20.4 & 3.52 / 3.52 & 88.5 / 88.9 \\
\quad ours, without the gist code & 30.4 / 30.6 & 37.2 / 36.7 & 4.14 / 4.13 & 138 / 133 \\
\quad ours, shared decoder & 30.5 / 30.8 & 34.3 / 34.8 & 4.18 / 4.18 & 148 / 149 \\
\addlinespace[2pt]
\quad NCM & 37.2 & 13.9 & 3.71 & 122 \\
\quad masked diffusion & 29.9 / 30.0 & 37.3 / 45.5 & 3.12 / 3.21 & 88.9 / 81.0 \\
\quad flat & 38.6 / 39.1 & 8.9 / 8.9 & 3.70 / 3.68 & 93.1 / 93.5 \\
\quad autoregressive, our decoder & 42.5 / 43.2 & 5.8 / 5.9 & 4.02 / 4.01 & 143 / 142 \\
\quad GPT & 42.8 / 42.6 & 5.9 / 5.8 & 4.03 / 4.03 & 142 / 146 \\
\midrule
\multicolumn{5}{@{}l}{\textit{XSum}} \\
\quad reference answers & 100 & 21.2 & 3.14 & 20.7 \\
\quad ours, encoded codes & 77.2 / 78.1 & 103 / 104 & 3.15 / 3.14 & 20.7 / 20.6 \\
\quad ours, shared decoder, encoded codes & 78.3 / 78.3 & 96.7 / 99.6 & 3.14 / 3.14 & 20.7 / 20.7 \\
\addlinespace[2pt]
\quad ours & 10.7 / 11.1 & 1{,}936 / 1{,}832 & 3.22 / 3.24 & 21.2 / 21.5 \\
\quad ours, gist code only & 11.7 / 12.1 & 1{,}440 / 1{,}361 & 3.18 / 3.20 & 20.8 / 21.1 \\
\quad ours, without the gist code & 13.9 / 13.8 & 714 / 736 & 3.19 / 3.20 & 21.8 / 22.0 \\
\quad ours, shared decoder & 11.0 / 11.0 & 1{,}917 / 1{,}872 & 3.21 / 3.24 & 21.2 / 21.7 \\
\addlinespace[2pt]
\quad NCM & 20.9 & 295 & 2.85 & 20.3 \\
\quad masked diffusion & 20.6 / 19.9 & 259 / 226 & 2.65 / 2.67 & 18.1 / 18.3 \\
\quad flat & 20.6 / 21.0 & 54.9 / 51.7 & 2.80 / 2.78 & 17.5 / 17.7 \\
\quad autoregressive, our decoder & 20.0 / 20.6 & 17.5 / 17.2 & 3.01 / 3.02 & 19.1 / 19.6 \\
\quad GPT & 23.1 / 21.7 & 23.4 / 24.5 & 3.03 / 2.98 & 20.5 / 19.5 \\
\quad first sentence of the article & 12.2 & 27.5 & 3.16 & 21.0 \\
\bottomrule
\end{tabular}

%% file: tables/tab_prompt_only.tex
\begin{tabular}{@{}lrrrrrrrrrrrr@{}}
\toprule
 & \multicolumn{4}{c}{iGSM (solution acc.)} & \multicolumn{4}{c}{TinyStories-Instruct (constraint acc.)} & \multicolumn{4}{c}{XSum (ROUGE-L)} \\
\cmidrule(lr){2-5}\cmidrule(lr){6-9}\cmidrule(l){10-13}
system & s0 & s1 & calls & TF & s0 & s1 & calls & TF & s0 & s1 & calls & TF \\
\midrule
\ours{}: gist + trace codes & 39.1 & 39.1 & 28 & 1.58 & 53.6 & 52.3 & 53 & 1.20 & 10.7 & 11.1 & 20 & 0.48 \\
\ours{}: gist code only & 35.7 & 34.6 & 15 & 1.24 & 28.9 & 24.7 & 12 & 0.48 & 11.7 & 12.1 & 12 & 0.32 \\
\ours{} without its gist code & 8.3 & 8.1 & 26 & 1.66 & 54.4 & 48.1 & 48 & 1.08 & 13.9 & 13.8 & 16 & 0.46 \\
\ours{} shared: gist + trace codes & 39.8 & 41.4 & 35 & 1.53 & 59.4 & 54.0 & 66 & 1.29 & 11.0 & 11.2 & 22 & 0.56 \\
\midrule
NCM & 4.2 & 21.1 & 12 & 1.73 & 53.6 & 53.6 & 12 & 0.58 & 20.9 & 20.7 & 9 & 1.11 \\
masked diffusion & 39.1 & 32.8 & 15 & 2.49 & 46.9 & 48.1 & 9 & 0.96 & 20.6 & 19.9 & 9 & 1.32 \\
flat & 11.7 & 11.5 & 45 & 4.93 & 41.8 & 38.5 & 48 & 3.70 & 20.6 & 21.1 & 16 & 1.23 \\
\midrule
GPT & 97.1 & 95.8 & 112 & 0.067$^\ast$ & 83.3 & 84.9 & 174 & 0.040$^\ast$ & 23.1 & 21.7 & 29 & 0.070$^\ast$ \\
autoregressive, our decoder & 87.0 & 87.5 & 113 & 0.031$^\ast$ & 84.9 & 85.8 & 176 & 0.017$^\ast$ & 20.0 & 20.6 & 27 & 0.021$^\ast$ \\
\midrule
first sentence of the article & -- & -- & -- & -- & -- & -- & -- & -- & 12.2 & -- & -- & -- \\
\bottomrule
\end{tabular}

%% file: tables/tab_causal.tex
\begin{tabular}{@{}lrrr@{}}
\toprule
 & edited step follows & other steps unchanged & other steps unchanged, gist code swapped \\
\midrule
\multicolumn{4}{@{}l}{\textit{iGSM, one value changed}} \\
\quad our decoder & 90.5 & 100.0 & 88.2 \\
\midrule
\multicolumn{4}{@{}l}{\textit{TinyStories-Instruct, one code swapped}} \\
\quad our decoder & 94.4 / 91.0 & 100.0 / 100.0 & 54.4 / 53.6 \\
\quad shared decoder & 93.7 / 93.4 & 92.6 / 92.9 & 59.8 / 63.3 \\
\midrule
\multicolumn{4}{@{}l}{\textit{XSum, one code swapped}} \\
\quad our decoder & 13.9 / 21.7 & 100.0 / 100.0 & 6.6 / 8.4 \\
\quad shared decoder & 13.9 / 21.7 & 86.5 / 83.1 & 7.4 / 7.2 \\
\bottomrule
\end{tabular}

%% file: tables/tab_depth.tex
\begin{tabular}{@{}lrrr@{}}
\toprule
system & seed & solution accuracy (log-odds) & sequential calls \\
\midrule
\ours{}: gist + trace codes, planned & 0 & +0.02 [$-$0.72, +0.80] & $-$0.39 [$-$0.82, +0.06] \\
 & 1 & +0.61 [$-$0.07, +1.42] & $-$0.59 [$-$1.05, $-$0.18] \\
\ours{}: gist code only, planned & 0 & +0.62 [$-$0.45, +1.64] & $-$0.39 [$-$0.61, $-$0.15] \\
 & 1 & +0.44 [$-$0.70, +1.48] & $-$0.51 [$-$0.73, $-$0.25] \\
\ours{} shared, planned & 0 & +0.42 [$-$0.21, +1.27] & $-$0.06 [$-$0.51, +0.43] \\
 & 1 & +0.77 [$-$0.02, +1.81] & $-$0.22 [$-$0.60, +0.24] \\
masked diffusion & 0 & +1.46 [+0.32, +2.46] & +1.12 [+0.31, +2.03] \\
 & 1 & +1.29 [+0.33, +1.94] & +1.25 [+0.33, +2.25] \\
flat & 0 & $-$0.19 [$-$1.69, +0.85] & +0.68 [$-$0.37, +1.64] \\
 & 1 & +0.21 [$-$0.76, +1.20] & +2.10 [+1.16, +3.04] \\
GPT & 0 & +0.42 [$-$0.27, +1.60] & $-$0.21 [$-$3.89, +4.07] \\
 & 1 & +1.14 [+0.46, +2.49] & +1.54 [$-$2.14, +5.35] \\
autoregressive, our decoder & 0 & +0.37 [$-$0.07, +0.80] & +2.27 [$-$2.21, +6.60] \\
 & 1 & +0.28 [$-$0.12, +0.77] & +0.65 [$-$4.49, +5.97] \\
local decoder, encoded codes, depth 4 & 0 & +0.15 [$-$0.22, +0.51] & $-$0.11 [$-$0.23, +0.00] \\
 & 1 & +0.08 [$-$0.32, +0.47] & $-$0.25 [$-$0.40, $-$0.05] \\
shared decoder, encoded codes, depth 4 & 0 & +0.52 [+0.14, +1.09] & +0.01 [$-$0.07, +0.08] \\
 & 1 & +0.23 [$-$0.16, +0.62] & +0.01 [$-$0.06, +0.09] \\
\bottomrule
\end{tabular}